\pdfoutput=1
\documentclass[11pt]{article}
\PassOptionsToPackage{table}{xcolor}
\usepackage[preprint]{acl}
\usepackage{times,latexsym}
\usepackage[T1]{fontenc}
\usepackage[utf8]{inputenc}
\usepackage{microtype,inconsolata}
\usepackage{amsmath,amssymb,graphicx,booktabs,tabularx,multirow,placeins}
\usepackage{xcolor}
\usepackage{url}
\definecolor{ruleline}{HTML}{4B5563}
\definecolor{hmP1}{HTML}{EEF6F1}
\definecolor{hmP2}{HTML}{D8ECE0}
\definecolor{hmP3}{HTML}{BDDFCB}
\definecolor{hmP4}{HTML}{A1D1B5}
\definecolor{hmP5}{HTML}{85C3A0}
\definecolor{hmN1}{HTML}{FCEFEF}
\definecolor{hmN2}{HTML}{F8DADA}
\definecolor{hmN3}{HTML}{F3BEBE}
\definecolor{hmN4}{HTML}{EC9E9E}
\definecolor{hmN5}{HTML}{E48282}
\definecolor{hmB1}{HTML}{F2F6FA}
\definecolor{hmB3}{HTML}{D6E4F0}
\definecolor{hmB4}{HTML}{C0D6E8}
\definecolor{hmA1}{HTML}{FDF5E6}
\definecolor{hmA2}{HTML}{F9E8C8}
\definecolor{mRidge}{HTML}{64748B}
\definecolor{mQwen}{HTML}{6D4AFF}
\definecolor{mGranite}{HTML}{0F62FE}
\definecolor{mDS}{HTML}{2563EB}
\definecolor{mGPT}{HTML}{10A37F}
\newcommand{\thd}[1]{#1}
\newcommand{\tgrp}[1]{\textbf{\boldmath #1}}
\newcommand{\theader}{}

\newcolumntype{R}{>{\raggedleft\arraybackslash}X}

\newcommand{\E}{\mathbb{E}}

\newtheorem{proposition}{Proposition}
\newtheorem{theorem}{Theorem}
\newenvironment{proof}{\par\noindent\textit{Proof.} }{\hfill$\square$\par}
\makeatletter
\let\inputtable\@@input
\ifacl@linenumbers
  \IfFormatAtLeastTF{2025-06-01}{%
    \RemoveFromHook{build/column/before}[lineno]
    \AddToHook{build/column/after}{%
      \setbox\@outputbox\vbox{\boxmaxdepth\@maxdepth
        \protected@write\@auxout{}{\string\def\string\@LN@column{\if@firstcolumn1\else2\fi}}%
        \box\@outputbox}}%
  }{}
\fi
\makeatother

\newcommand{\stat}[1]{\ifcsname data@#1\endcsname\csname data@#1\endcsname\else\PackageError{data}{Missing table entry #1}{}\fi}
\expandafter\def\csname data@gw-band\endcsname{3.033}
\expandafter\def\csname data@gw-double\endcsname{19.94}
\expandafter\def\csname data@gw-end\endcsname{0.944}
\expandafter\def\csname data@gw-fit\endcsname{$-$0.121}
\expandafter\def\csname data@gw-fit-ci\endcsname{[$-$0.472, $-$0.097]}
\expandafter\def\csname data@gw-fraction\endcsname{41.92}
\expandafter\def\csname data@gw-h1\endcsname{25.19}
\expandafter\def\csname data@gw-h2\endcsname{33.78}
\expandafter\def\csname data@gw-h3\endcsname{41.81}
\expandafter\def\csname data@gw-new\endcsname{0.225}
\expandafter\def\csname data@gw-new-ci\endcsname{[$-$0.001, 0.331]}
\expandafter\def\csname data@gw-pictures\endcsname{15,656}
\expandafter\def\csname data@gw-primary-gap\endcsname{0.013}
\expandafter\def\csname data@gw-start\endcsname{1.625}
\expandafter\def\csname data@gw-total\endcsname{17,743}

\expandafter\def\csname data@act-cw-both\endcsname{386}
\expandafter\def\csname data@act-cw-ci\endcsname{[$-$1.80, 1.20]}
\expandafter\def\csname data@act-cw-echo\endcsname{276}
\expandafter\def\csname data@act-cw-gap\endcsname{$-$0.20}
\expandafter\def\csname data@act-cw-n\endcsname{499}
\expandafter\def\csname data@act-mw-both\endcsname{17}
\expandafter\def\csname data@act-mw-ci\endcsname{[$-$1.31, 1.72]}
\expandafter\def\csname data@act-mw-gap\endcsname{0.20}
\expandafter\def\csname data@act-mw-n\endcsname{991}
\expandafter\def\csname data@detail-cw-loss\endcsname{4}
\expandafter\def\csname data@detail-cw-win\endcsname{170}

\expandafter\def\csname data@dep-rs-ci\endcsname{[24.30, 37.37]}
\expandafter\def\csname data@dep-rs-current\endcsname{344}
\expandafter\def\csname data@dep-rs-full\endcsname{402}
\expandafter\def\csname data@dep-rs-gap\endcsname{30.82}
\expandafter\def\csname data@dep-rs-n\endcsname{286}
\expandafter\def\csname data@dep-rs-short\endcsname{282}
\expandafter\def\csname data@dep-rs-special\endcsname{6}

\expandafter\def\csname data@last-check-all\endcsname{10,429}
\expandafter\def\csname data@last-full-linear\endcsname{11,261}
\expandafter\def\csname data@last-full-pairs\endcsname{1,834}
\expandafter\def\csname data@last-full-remaining\endcsname{6,198,779}
\expandafter\def\csname data@last-full-threshold\endcsname{19}
\expandafter\def\csname data@last-full-total\endcsname{536,878,650}
\expandafter\def\csname data@last-full-use\endcsname{11,280}

\expandafter\def\csname data@read-qwen-adapt\endcsname{86.79}
\expandafter\def\csname data@read-qwen-stack\endcsname{87.96}
\expandafter\def\csname data@read-qwen-stack-wins\endcsname{4}

\expandafter\def\csname data@ex-by-six-A-2\endcsname{8.23}
\expandafter\def\csname data@ex-by-six-B-2\endcsname{7.60}
\expandafter\def\csname data@ex-curr\endcsname{96}
\expandafter\def\csname data@ex-from-fix\endcsname{92.6}
\expandafter\def\csname data@ex-rci\endcsname{[$-$1.62, 2.41]}
\expandafter\def\csname data@ex-remainder\endcsname{0.42}

\expandafter\def\csname data@v2-fr-cw-dsv4-latp50\endcsname{1056}
\expandafter\def\csname data@v2-fr-cw-gpt63-latp50\endcsname{2636}
\expandafter\def\csname data@v2-fr-mw-dsv4-latp50\endcsname{1349}
\expandafter\def\csname data@v2-fr-mw-gpt63-latp50\endcsname{2746}
\expandafter\def\csname data@v2-fr-rs-dsv4-latp50\endcsname{1068}
\expandafter\def\csname data@v2-fr-rs-gpt63-latp50\endcsname{2920}
\expandafter\def\csname data@v2-gen-cw-qwen7b-gap\endcsname{11.06}
\expandafter\def\csname data@v2-gen-cw-qwen7b-indep\endcsname{14.04}
\expandafter\def\csname data@v2-gen-cw-qwen7b-proj\endcsname{$-$24.83}
\expandafter\def\csname data@v2-gw-llm-F\endcsname{38.92}
\expandafter\def\csname data@v2-gw-llm-dbl\endcsname{15.38}
\expandafter\def\csname data@v2-gw-llm-gap\endcsname{0.125}
\expandafter\def\csname data@v2-gw-llm-gap-ci\endcsname{[$-$0.051, 0.207]}
\expandafter\def\csname data@v2-gw-llm-len\endcsname{2.070}
\expandafter\def\csname data@v2-gw-llm-rem\endcsname{51.42}
\expandafter\def\csname data@v2-gw-llm-ret\endcsname{96.2}
\expandafter\def\csname data@v2-gw-llm-t1\endcsname{25.59}
\expandafter\def\csname data@v2-gw-llm-t2\endcsname{34.93}
\expandafter\def\csname data@v2-gw-llm-t3\endcsname{44.41}
\expandafter\def\csname data@v2-gw-llm-w0\endcsname{1.637}
\expandafter\def\csname data@v2-gw-llm-w1\endcsname{0.795}
\expandafter\def\csname data@v2-gw-llmd-gap\endcsname{$-$0.049}
\expandafter\def\csname data@v2-gw-llmd-gap-ci\endcsname{[$-$0.189, 0.007]}
\expandafter\def\csname data@v2-gw-llmd-len\endcsname{2.083}
\expandafter\def\csname data@v2-gw-llmd-rem\endcsname{55.71}
\expandafter\def\csname data@v2-gw-llmd-ret\endcsname{101.6}
\expandafter\def\csname data@v2-gw-llmd-t1\endcsname{24.92}
\expandafter\def\csname data@v2-gw-llmd-t2\endcsname{34.31}
\expandafter\def\csname data@v2-gw-llmd-t3\endcsname{42.95}
\expandafter\def\csname data@v2-gw-llmd-w0\endcsname{1.677}
\expandafter\def\csname data@v2-gw-llmd-w1\endcsname{0.743}
\expandafter\def\csname data@v2-lat-4b-2s-mean\endcsname{304}
\expandafter\def\csname data@v2-lat-4b-cl-mean\endcsname{423}
\expandafter\def\csname data@v2-lat-4b-cl-p50\endcsname{319}
\expandafter\def\csname data@v2-lat-7b-2s-mean\endcsname{199}
\expandafter\def\csname data@v2-lat-7b-lora-mean\endcsname{248}
\expandafter\def\csname data@v2-lat-7b-lora-p50\endcsname{209}
\expandafter\def\csname data@v2-llm-rec-timely-f1\endcsname{80.16}
\expandafter\def\csname data@v2-shlora-cw-ci\endcsname{[1.30, 8.87]}
\expandafter\def\csname data@v2-shlora-cw-g25\endcsname{$-$4.76}
\expandafter\def\csname data@v2-shlora-cw-gap\endcsname{5.14}
\expandafter\def\csname data@v2-shlora-cw-indep\endcsname{8.13}
\expandafter\def\csname data@v2-shlora-cw-proj\endcsname{$-$21.42}
\expandafter\def\csname data@v2-shlora-cw-rstar\endcsname{0.130}
\expandafter\def\csname data@v2-shlora-mw-ci\endcsname{[$-$0.86, 0.40]}
\expandafter\def\csname data@v2-shlora-mw-gap\endcsname{$-$0.23}
\expandafter\def\csname data@v2-shlora-rs-ci\endcsname{[$-$4.00, 2.08]}
\expandafter\def\csname data@v2-shlora-rs-gap\endcsname{$-$0.92}
\expandafter\def\csname data@v2-t2-imp-dev15\endcsname{12.0}
\expandafter\def\csname data@v2-t2-imp-drep\endcsname{0.0}
\expandafter\def\csname data@v2-t2-pat-dev15\endcsname{32.6}
\expandafter\def\csname data@v2-t2-pat-drep\endcsname{63.2}

\expandafter\def\csname data@fs-cw-qwen4b-indep\endcsname{7.22}
\expandafter\def\csname data@fs-cw-gpt63-proj\endcsname{$-$5.84}
\expandafter\def\csname data@sel-cw-qwen4b-rfix\endcsname{0.455}
\expandafter\def\csname data@sel-cw-qwen7b-gap\endcsname{15.67}
\expandafter\def\csname data@sel-cw-qwen7b-rfix\endcsname{0.481}
\expandafter\def\csname data@sel-cw-granite2b-ns\endcsname{$-$17.80}
\expandafter\def\csname data@sel-cw-granite2b-rfix\endcsname{0.448}
\expandafter\def\csname data@sel-cw-ridge4b-ns\endcsname{$-$5.49}
\expandafter\def\csname data@sel-cw-ridge4b-rfix\endcsname{0.390}
\expandafter\def\csname data@sel-cw-ridge2b-gap\endcsname{8.88}
\expandafter\def\csname data@sel-cw-ridge2b-rfix\endcsname{0.386}
\expandafter\def\csname data@fs-rs-dsv4-g25\endcsname{1.27}
\expandafter\def\csname data@fs-rs-dsv4-g25-ci\endcsname{[$-$0.25, 2.81]}
\expandafter\def\csname data@fs-rs-dsv4-rstar\endcsname{0.273}
\expandafter\def\csname data@ex-fix-lo\endcsname{$-$0.44}
\expandafter\def\csname data@ex-fix-hi\endcsname{$-$3.07}
\expandafter\def\csname data@cl-qwen-pat-F\endcsname{55.2}
\expandafter\def\csname data@cl-qwen-pat-D\endcsname{55.2}
\expandafter\def\csname data@cl-qwen-pat-Gate\endcsname{56.5}
\expandafter\def\csname data@cl-qwen-pat-fg\endcsname{$-$1.30}
\expandafter\def\csname data@cl-qwen-pat-fg-ci\endcsname{[$-$2.43, $-$0.18]}
\expandafter\def\csname data@cl-qwen-pat-spg\endcsname{$-$1.29}
\expandafter\def\csname data@cl-qwen-pat-slot\endcsname{$-$0.56}
\expandafter\def\csname data@cl-qwen-pat-slotD\endcsname{78.9}
\expandafter\def\csname data@cl-qwen-pat-fd\endcsname{0.0}
\expandafter\def\csname data@cl-qwen-pat-uS\endcsname{0.860}
\expandafter\def\csname data@cl-qwen-pat-uG\endcsname{0.700}
\expandafter\def\csname data@cl-qwen-pat-dev15\endcsname{74.2}
\expandafter\def\csname data@cl-qwen-pat-drep\endcsname{97.2}
\expandafter\def\csname data@cl-qwen-r0-F\endcsname{45.9}
\expandafter\def\csname data@cl-qwen-r0-D\endcsname{13.9}
\expandafter\def\csname data@cl-qwen-r0-Gate\endcsname{29.0}
\expandafter\def\csname data@cl-qwen-r0-fg\endcsname{16.88}
\expandafter\def\csname data@cl-qwen-r0-spg\endcsname{0.90}
\expandafter\def\csname data@cl-qwen-r0-slotD\endcsname{78.8}
\expandafter\def\csname data@cl-qwen-r0-fd\endcsname{31.9}
\expandafter\def\csname data@cl-qwen-r0-one\endcsname{94.9}
\expandafter\def\csname data@cl-qwen-r1-fg\endcsname{1.20}
\expandafter\def\csname data@cl-qwen-r1-spg\endcsname{$-$2.91}
\expandafter\def\csname data@cl-qwen-w0-F\endcsname{51.9}
\expandafter\def\csname data@cl-qwen-w0-Gate\endcsname{32.6}
\expandafter\def\csname data@cl-qwen-w0-fg\endcsname{19.30}
\expandafter\def\csname data@cl-qwen-w0-fg-ci\endcsname{[17.03, 21.57]}
\expandafter\def\csname data@cl-qwen-w0-spg\endcsname{0.99}
\expandafter\def\csname data@cl-qwen-w0-slot\endcsname{3.20}
\expandafter\def\csname data@cl-qwen-w0-slot-ci\endcsname{[2.66, 3.73]}
\expandafter\def\csname data@cl-qwen-w0-fd\endcsname{36.6}
\expandafter\def\csname data@cl-qwen-w0-dev15\endcsname{28.8}
\expandafter\def\csname data@cl-a-pat-fg\endcsname{1.58}
\expandafter\def\csname data@cl-a-pat-spg\endcsname{$-$1.96}
\expandafter\def\csname data@cl-a-r1-spg\endcsname{$-$10.80}
\expandafter\def\csname data@cl-a-w0-fg\endcsname{17.80}
\expandafter\def\csname data@cl-a-w0-slot\endcsname{3.14}
\expandafter\def\csname data@cl-b-pat-fg\endcsname{1.88}
\expandafter\def\csname data@cl-b-w0-fg\endcsname{19.45}
\expandafter\def\csname data@cl-b-w0-slot\endcsname{3.37}
\expandafter\def\csname data@cl-qwen-pat-be\endcsname{$-$1.28}
\expandafter\def\csname data@cl-qwen-pat-be-ci\endcsname{[$-$2.38, $-$0.17]}
\expandafter\def\csname data@spg-cut-max\endcsname{5.48}
\expandafter\def\csname data@spg-k2-worse\endcsname{13}
\expandafter\def\csname data@spg-k2-better\endcsname{1}
\expandafter\def\csname data@spg-k2-slot-worse\endcsname{16}
\expandafter\def\csname data@spg-cut-worse\endcsname{6}
\expandafter\def\csname data@spg-cut-better\endcsname{5}
\expandafter\def\csname data@spg-cut-slot-worse\endcsname{17}
\expandafter\def\csname data@gate-a-D-fin\endcsname{60.0}
\expandafter\def\csname data@gate-a-E-fin\endcsname{47.1}
\expandafter\def\csname data@gate-a-L-fin\endcsname{50.0}
\expandafter\def\csname data@gate-b-D-fin\endcsname{46.3}
\expandafter\def\csname data@gate-b-E-fin\endcsname{46.2}
\expandafter\def\csname data@gate-b-L-fin\endcsname{56.7}

\expandafter\def\csname data@sh-rec-t-f1\endcsname{80.44}
\expandafter\def\csname data@sh-pat-F\endcsname{53.8}
\expandafter\def\csname data@sh-pat-D\endcsname{54.2}
\expandafter\def\csname data@sh-pat-Gate\endcsname{54.9}
\expandafter\def\csname data@sh-pat-fg\endcsname{$-$1.07}
\expandafter\def\csname data@sh-pat-slot\endcsname{$-$0.19}
\expandafter\def\csname data@sh-pat-fd\endcsname{$-$0.4}
\expandafter\def\csname data@sh-r0-fd\endcsname{29.6}
\expandafter\def\csname data@sh-w0-fg\endcsname{17.42}
\expandafter\def\csname data@sh-w0-slot\endcsname{3.01}
\expandafter\def\csname data@sh-w0-fd\endcsname{34.8}
\expandafter\def\csname data@sep-w5-spg\endcsname{1.30}

\title{To Wait or Not to Wait:\\When Timely Replies Matter for Interactive Agents}
\author{%
  Qiang Ma\textsuperscript{1}\qquad
  Zhiyuan Wang\textsuperscript{2}\qquad
  Ziyuan Qin\textsuperscript{3}\qquad
  Lequan Yu\textsuperscript{1,*}\\[4pt]
  \normalfont\small
  \textsuperscript{1}The University of Hong Kong\qquad
  \textsuperscript{2}City University of Hong Kong\qquad
  \textsuperscript{3}Emory University\\[2pt]
  \normalfont\footnotesize\textsuperscript{*}Corresponding author%
}
\makeatletter
\ifacl@anonymize\else
  \hypersetup{pdftitle={To Wait or Not to Wait: When Timely Replies Matter for Interactive Agents},
              pdfauthor={Qiang Ma, Zhiyuan Wang, Ziyuan Qin, Lequan Yu}}
\fi
\makeatother
\begin{document}
\maketitle
\begin{abstract}
As LLM agents execute multi-step tasks, human oversight shifts to high-level intent and mid-course correction, making \emph{when to wait for feedback} a central decision. Always waiting adds latency, whereas committing early risks errors; yet early commitment only delays a reply rather than discarding it. We formalize this \emph{Wait-vs.-Delay} boundary and audit when waiting pays off across stopping games (\textsc{GuessWhat?!}), three dialogue corpora with five LLMs, and closed-loop ConvLab-2 simulation. Three gates shape wait utility: reply invariance and user repair determine whether extra waiting adds value, whereas scoring granularity sets concentration rankings and gain amplification. Under reply invariance, exact counterfactual pruning cuts 51.4\% of waits for Qwen3-4B (41.9\% for a GRU) with zero decision changes. On CrossWOZ, concentrating waits beats deployable selectors by 11.6--15.7 points for fine-tuned LLMs under slot-exact scoring, yet reverses to a 13.8--17.8 point loss without slots. In ConvLab-2, curbing repeats lifts Qwen3-4B's second-wait finish gain from $-$1.3 to 19.3 points while raising slot-fill gain to only 3.2 points; concentration then adds no significant gain yet opens a 32--37 point waited-vs.-unwaited gap. Timing audits should therefore check reply invariance, scoring granularity, user repair, and between-arm gaps.
\end{abstract}

\section{Introduction}
As LLM agents take on multi-step execution (from tool-using assistants
\citep{yao2025taubench,specactions} to streaming voice and dialogue systems
\citep{moshi2024,skantze2021}), human oversight shifts toward high-level intent
and mid-course correction. When instructions or corrections arrive
incrementally, an agent must decide whether to \emph{pause for the incoming
reply before committing, or commit early and fold the delayed reply into later
turns}. Always waiting adds latency and slows interaction, while blind execution
risks costly mistakes. Prior turn-taking \citep{turngpt,lin2021predict} and proactive-clarification
work \citep{deng2023proactive,li2026cigask} studies when to pause or ask for
missing information, weighing utility against user effort \citep{voicom} and
timing mid-task questions \citep{timing}. Yet proactive clarification asks for information that arrives only if solicited
(or exogenously injected; \citealp{timing}); in \emph{Wait-vs.-Delay}, a reply
is already in transit and only pre-reply commitment differs.

\begin{figure}[t]
\centering
\includegraphics[width=\linewidth]{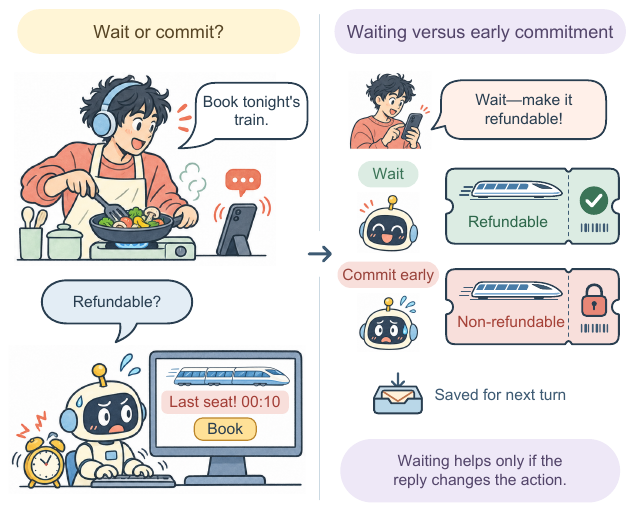}
\caption{\textbf{Wait vs.\ delay in interactive agents (illustrative
scenario).} When a user clarification arrives before an irreversible action
(\textbf{Left}), committing early preserves the message for later turns
(\textbf{Right}); waiting helps only if it changes the current action.}
\label{fig:overview}
\end{figure}

\begin{figure*}[t]
\centering
\includegraphics[width=\textwidth]{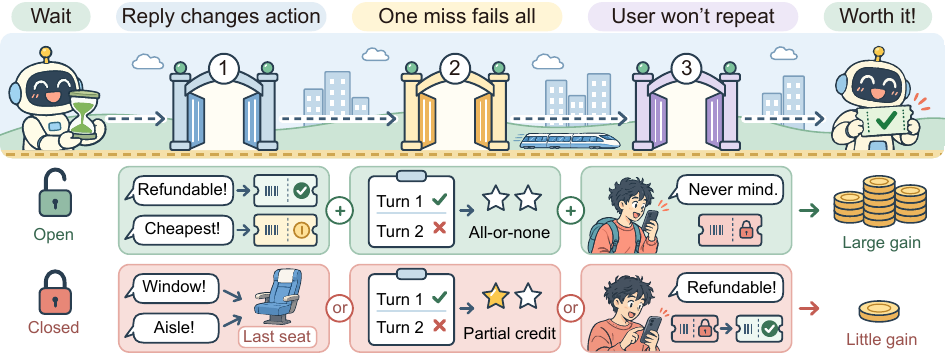}
\caption{\textbf{Three gates governing wait value across our audited settings.}
\textbf{Gate~1} (\S\ref{sec:games}): reply-invariant waits prune losslessly
(51.4\% for Qwen3-4B). \textbf{Gate~2} (\S\ref{sec:turns}, \S\ref{sec:sim}):
slot-exact scoring favors concentrated waits over deployable selectors and
amplifies finish gains, whereas dropping slots reverses that ranking and turn-level
partial credit flips the ceiling (closed-loop slot-fill gains stay 3.0--3.2~pp).
\textbf{Gate~3} (\S\ref{sec:sim}): in ConvLab-2, patient repeats shrink
Qwen3-4B's finish gain from +19.3 to $-$1.3~pp (shared LoRA: +17.4 to $-$1.1~pp;
$F{-}D$: +34.8 to $-$0.4~pp). Scenes are illustrative.}
\label{fig:gates}
\end{figure*}

\begin{figure}[t]
\centering
\includegraphics[width=0.88\linewidth]{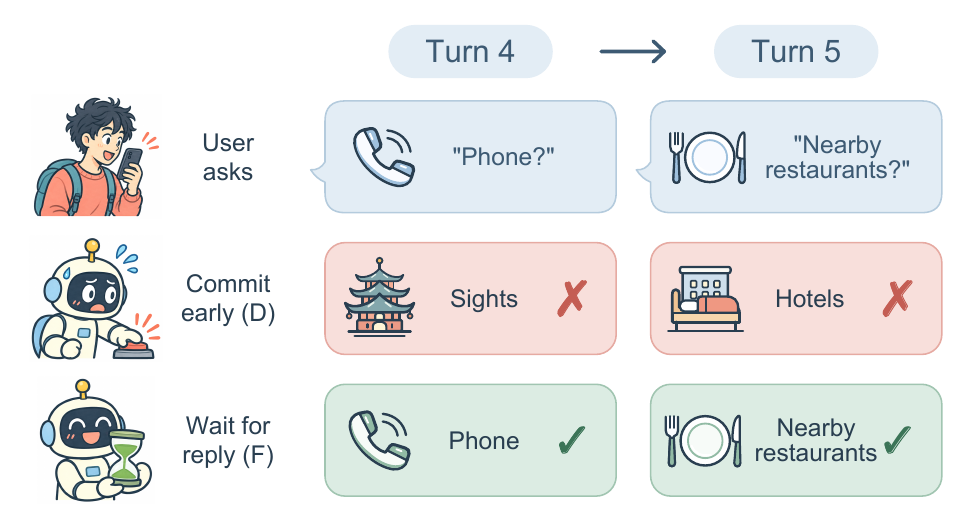}
\caption{\textbf{Wait vs.\ delay in a recorded CrossWOZ dialogue (turns 4--5).}
Committing early guesses \emph{Sights} and \emph{Hotels}, whereas waiting for
the incoming user turns conditions both commitments on \emph{Phone} and
\emph{Nearby restaurants}.}
\label{fig:example}
\end{figure}

We show that \textbf{the realized value of waiting is far narrower, and far more
sensitive to evaluation design, than static replay suggests.} Committing early
merely \emph{delays} when a reply enters context (Figure~\ref{fig:overview};
dialogue example in Figure~\ref{fig:example}). Beyond this distinction, our
contribution is its \emph{algebraic structure} and \emph{empirical magnitude}
across three distinct gates (Figure~\ref{fig:gates}): reply invariance
(\textbf{RQ1}) and closed-loop repair (\textbf{RQ3}) determine whether an extra
wait adds value at all, while scoring granularity (\textbf{RQ2}) controls both
concentration rankings and how strongly all-or-nothing metrics amplify
gains, an interplay obscured by static replay
\citep{taskinter,laban2026lost,he2026impatient}.

To isolate timing from perception noise or latency jitter, we audit
controllable dialogue testbeds with finite replies, multi-granularity labels,
and modular simulators across three questions:
\begin{itemize}
\item \textbf{RQ1 (Reply invariance, \S\ref{sec:decision}--\ref{sec:games}):}
Under fixed replies, how many waits are needed to reproduce every choice?
\item \textbf{RQ2 (Scoring granularity, \S\ref{sec:turns}):} Under an equal
budget in task-oriented dialogue (TOD) replay, does concentration survive
partial credit, coarser targets, and deployable rivals?
\item \textbf{RQ3 (Closed-loop repair, \S\ref{sec:sim}):} When early actions
reshape later turns, how does repetition shape wait value and outcome gaps?
\end{itemize}

Across stopping games, three TOD corpora with five LLMs (Qwen3-4B,
Qwen2.5-Coder-7B, Granite-3.3-2B, DeepSeek-V4-Pro, GPT-6.3-Astra), and
ConvLab-2:
\begin{itemize}
\item \textbf{Many waits prune losslessly (RQ1).} \emph{Counterfactual Wait
Pruning} cuts \stat{v2-gw-llm-rem}\% of waits for Qwen3-4B (\stat{gw-fraction}\%
for GRU) on \textsc{GuessWhat?!} with zero decision changes over enumerated
replies.
\item \textbf{Concentration hinges on scoring granularity (RQ2).} On CrossWOZ,
concentration beats the one-wait ceiling for all nine models (LLM and linear
readers) with slots yet loses without slots or under turn-level partial credit;
trained readers reverse against deployable selectors
(+\stat{sel-cw-ridge2b-gap} to +\stat{sel-cw-qwen7b-gap}~pp $\to$
\stat{sel-cw-ridge4b-ns} to \stat{sel-cw-granite2b-ns}~pp), with parallel
Selector reversals on RiSAWOZ and no ceiling gain on MultiWOZ.
\item \textbf{User repair sets closed-loop utility (RQ3).} In ConvLab-2,
curbing repeats lifts Qwen3-4B's finish gain from \stat{cl-qwen-pat-fg} to
\stat{cl-qwen-w0-fg}~pp vs.\ \stat{sh-w0-slot}--\stat{cl-qwen-w0-slot}~pp on
slots (replicated across shared LoRA and MLPs); concentration never
significantly improves slots yet opens a 30--37~pp waited-vs.-unwaited gap.
\end{itemize}

We summarize four audit guidelines and release code and numerical audit packets.

\section{The Wait-vs.-Delay boundary}
\label{sec:decision}
Consider an agent choosing when to commit across two adjacent decision points
while user replies arrive sequentially. Committing early does not erase a reply:
the arriving message still joins later history. To isolate the value of
conditioning \emph{before} commitment across our three audits, we compare fixed
timing rules, adaptive single-wait policies, an analytical wait-concentration
benchmark (\emph{Split}), and hindsight ceilings (Table~\ref{tab:rules}).

\paragraph{Why two adjacent decision points?}
Two consecutive turns form the smallest unit where waits interact: conditioning
on a first reply can alter a second wait's marginal value. We analyze this unit
under fixed continuations (\S\ref{sec:games}) and replay (\S\ref{sec:turns}),
then track two-turn commitments across 15-turn closed-loop dialogues
(\S\ref{sec:sim}).

\begin{table}[t]
\centering\begingroup\footnotesize\arrayrulecolor{ruleline}
\setlength{\tabcolsep}{3.0pt}
\begin{tabular}{@{}l l c l@{}}
\toprule
\tgrp{Rule (symbol)} & \tgrp{Waits at} & \tgrp{Budget} & \tgrp{Uses}\\
\midrule
Early ($D$) & Neither turn & 0 & Fixed\\
Single ($E$, $L$) & 1st or 2nd turn & 1 & Fixed\\
Full ($F$) & Both turns & 2 & Fixed\\
One-wait (One+) & 1st split & $\le 1$ & Branches\\
Selector & 1st or 2nd turn & 1 & Pre-reply\\
Gate & 1st, 2nd, or none & $\le 1$ & Pre-reply\\
Split & Half $F$, half $D$ & avg.\ 1 & Cohort\\
Oracle ($O$, $O^+$) & Best $\le 1$ wait & $\le 1$ & Hindsight\\
\bottomrule
\end{tabular}
\endgroup
\caption{Timing rules over two target turns. One+ (\S\ref{sec:games}) waits at
the first turn where enumerated replies disagree; Selector (\S\ref{sec:turns})
and Gate (\S\ref{sec:sim}) are deployable pre-reply rules; Split is an
analytical concentration benchmark. $O$ takes the better of $E,L$ and $O^+$ the
best of $D,E,L$ in hindsight.}
\label{tab:rules}
\end{table}

\paragraph{Formalizing stopping under fixed continuation.}
In a three-turn stopping game, an assistant may guess after one reply, ask a
second question, or ask a third; stopping is committed while a reply is in
transit, whereas the final guess always uses all observed replies. Let $R_t$ be
the payoff of stopping after turn $t$ (net of step cost), $B$ be public state
before the first reply $X$, and $Z$ be public information before the second
reply $Y$. Conditioning on $B=b$ (suppressed in notation), write
$s_x=\E[R_1\mid x]$ for immediate stopping, and let
$u_x=\E_{Z,Y\mid x}\max_{t=2,3}\E[R_t\mid x,Z,Y]$ and
$v_x=\E_{Z\mid x}\max_{t=2,3}\E[R_t\mid x,Z]$ be continuation payoffs with or
without waiting for $Y$. Set $d_x=u_x-s_x$ (value of continuing) and
$g_x=u_x-v_x\ge 0$ (value of waiting for $Y$).

\begin{proposition}
\label{prop:stop}
Let $z_+=\max(z,0)$ and $h_X=\min\{(d_X)_+,g_X\}$. Conditional on $b$,
the optimal gain of full waiting over the best single wait equals
\begin{equation}
\label{eq:stop}
\min\left\{
\E[(d_X)_+],\,\E[(-d_X)_+],\,
\E[h_X]\right\}.
\end{equation}
\end{proposition}
\begin{proof}
The gain over $L$ is $\E\max(s_X,u_X)-\max(\E s_X,\E u_X)$, the smaller of
$\E[(d_X)_+]$ and $\E[(-d_X)_+]$. The gain over $E$ is
$\E[\max(s_X,u_X)-\max(s_X,v_X)]=\E[h_X]$.
\end{proof}

Equation~\ref{eq:stop} yields two necessary conditions within state $b$: first
replies must disagree on stopping vs.\ continuing, and the second reply must
help on a continue branch (e.g., for equiprobable $d_x\in\{-0.3,0.2\}$, placing
$g_x=0.4$ on the stop branch gives zero gain vs.\ $0.1$ on the continue branch).
This isolates \textbf{Gate~1} under fixed continuations, additive costs, and
exact expectations (\S\ref{sec:games}); when early actions do not end the
dialogue, realized payoff also depends on joint scoring (\textbf{Gate~2},
\S\ref{sec:turns}, Eq.~\ref{eq:budget}) and closed-loop repair (\textbf{Gate~3},
\S\ref{sec:sim}).

\section{Boundary I: Reply invariance in stopping}
\label{sec:games}
\begin{figure*}[t]
\centering
\includegraphics[width=\textwidth]{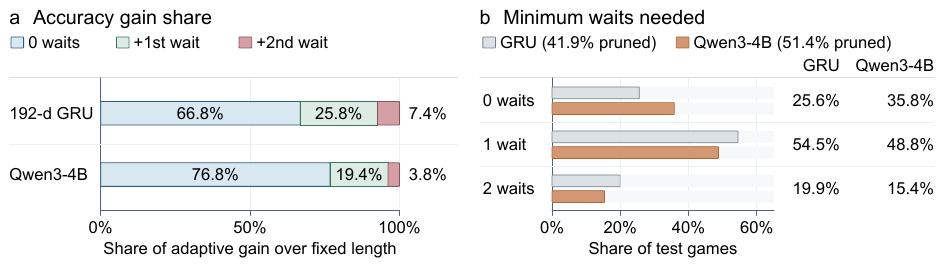}
\caption{\textbf{Reply-invariant wait pruning on \textsc{GuessWhat?!} (17,743
test games).} (a) Full waiting's ($F$) adaptive gain over fixed length
($\approx$2.07 turns) split into \texttt{0 waits} (early commit $D$),
\texttt{+1st wait} (reaching One+), and \texttt{+2nd wait} (reaching $F$): One+
($\le 1$ wait) captures 92.6\% for GRU and 96.2\% for Qwen3-4B. (b) Minimum
waits per game for identical choices: exact pruning removes \stat{gw-fraction}\%
of waits for GRU and \stat{v2-gw-llm-rem}\% for Qwen3-4B.}
\label{fig:games}
\end{figure*}

To test \textbf{Gate~1} (\textbf{RQ1}), we replay all \stat{gw-total} complete
\textsc{GuessWhat?!} test games (\stat{gw-pictures} pictures) with $\ge 3$
human question--answer turns \citep{guesswhat}, evaluating a LoRA Qwen3-4B-Instruct
reader \citep{qwen,lora} and a 192-d GRU reference (two seeds plus a
picture-disjoint split removing image overlap; Appendices~\ref{app:games}
and~\ref{app:v2}) with frozen checkpoints across timing rules.

\paragraph{Counterfactual wait pruning.}
Given the current question and history, we check a deterministic policy's
stopping choice under every possible reply (\texttt{Yes}, \texttt{No},
\texttt{N/A}); if all branches agree, it commits early, else it waits. By
induction over a fixed reader and finite reply space, this offline rule uses the
exact minimum waits needed to reproduce every stop and final guess on every
reply, since arriving answers still enter later history. Capping waits at one
(the first branch split) yields \emph{One+}.

\begin{table}[t]
\centering\begingroup\footnotesize\arrayrulecolor{ruleline}
\setlength{\tabcolsep}{2.2pt}
\begin{tabularx}{\linewidth}{@{}>{\raggedright\arraybackslash}X r r r r r r@{}}
\toprule
\multirow{2}{*}{\tgrp{Reader}} & \multirow{2}{*}{\tgrp{Turns}} & \multicolumn{4}{c}{\tgrp{Accuracy (\%)}} & \multirow{2}{*}{\tgrp{Gap}}\\
\cmidrule(lr){3-6}
 & & \thd{Fixed} & \thd{$D$} & \thd{One+} & \thd{$F$} & \\
\midrule
\inputtable tables/main/tab2_games.tex
\bottomrule
\end{tabularx}
\endgroup
\caption{Matched-length accuracy (\%) on \textsc{GuessWhat?!} (top: Qwen3-4B;
bottom: 192-d GRU). Gap is $F-\mathrm{One+}$ (pp; shading: green $+$, red $-$,
darker $=$ larger).}
\label{tab:matchnative}
\end{table}

\paragraph{Wait redundancy grows with an LLM reader.}
Scaling from GRU to LoRA Qwen3-4B lifts accuracy across turns 1--3
(\stat{v2-gw-llm-t1}\%/\stat{v2-gw-llm-t2}\%/\stat{v2-gw-llm-t3}\%;
\stat{v2-gw-llm-F}\% under $F$ at \stat{v2-gw-llm-len} turns,
Table~\ref{tab:matchnative}), yet increases wait redundancy: pruning cuts
\stat{v2-gw-llm-rem}\% of waits (\stat{v2-gw-llm-w0}~$\to$~\stat{v2-gw-llm-w1}/game,
Figure~\ref{fig:games}b), leaving \stat{v2-gw-llm-dbl}\% of games needing two
waits. At matched length, One+ keeps \stat{v2-gw-llm-ret}\% of fixed-horizon
gains (83.5\% above $D$; gap \stat{v2-gw-llm-gap}~pp, \stat{v2-gw-llm-gap-ci}).
Invariance occurs when prior turns already isolate a target or leave all
branches ambiguous; on the picture-disjoint split, pruning cuts
\stat{v2-gw-llmd-rem}\% of waits (gap \stat{v2-gw-llmd-gap}~pp).

\paragraph{Cross-architecture verification and Eq.~\ref{eq:stop}.}
The 192-d GRU (\stat{gw-h1}\%/\stat{gw-h2}\%/\stat{gw-h3}\%) follows this
pattern. Under compact flags solved by backward induction ($c=0.05$), every
first reply favors continuing and zeroes Eq.~\ref{eq:stop}'s optimal gain
(Table~\ref{tab:ap-guess-branches}), while validation-fitted $F$ differs from
the test-optimal single wait by \stat{gw-fit}~pp (\stat{gw-fit-ci};
\stat{gw-primary-gap}~pp vs.\ validation; Table~\ref{tab:ap-guess-primary}). With
full confidence features (20,000 picture-clustered draws), pruning cuts
\stat{gw-fraction}\% of waits (\stat{gw-start}~$\to$~\stat{gw-end}/game;
\stat{gw-double}\% needing two waits), and One+ keeps \stat{ex-from-fix}\% of
fixed-horizon gains (gap \stat{gw-new}~pp, \stat{gw-new-ci};
Figure~\ref{fig:games}a). Reply invariance thus \emph{widens} with our LLM
reader.

\phantomsection
\paragraph{Extension: When replies are noisy.}
\label{sec:brief}
Reply noise tightens Gate~1 further: in three-question identification with a
noisy channel of total-variation separation $\tau$, a second wait can require
$\tau>1/2$ to beat one wait (Appendix~\ref{app:signal}). On indirect Circa
answers \citep{circa} (signed yes-rate separation $\delta$), Qwen3-4B and
Granite-2B clear $1/2$ with question context ($\delta=0.855/0.780$) but fail
from the reply alone ($\delta=0.417/0.385$; Appendix~\ref{app:indirect}).

\section{Boundary II: Scoring granularity in multi-turn replay}
\label{sec:turns}
Even when arriving replies alter the current action, waiting's measured payoff
still hinges on how turns are scored (\textbf{Gate~2}, \textbf{RQ2}). We audit
this gate in task-oriented dialogue (TOD), where the agent must act on
\emph{both} target turns under teacher-forced history across MultiWOZ~2.1
\citep{woz,mwcor}, CrossWOZ \citep{crosswoz}, and RiSAWOZ \citep{risa}.

\subsection{Slot granularity and fresh user requests}
We first fit linear heads on frozen representations at turns 2--3 to diagnose
what drives large slot-exact wait gains before testing equal-budget allocation
across generative LLMs in \S\ref{sec:allocation}. Writing $a,x\in\{0,1\}$ (and
$b,y\in\{0,1\}$) for early/timely exactness at the first (second) turn gives
$F=xy$, $E=xb$, $L=ay$, and $D=ab$; beating the single-wait oracle $O=E\lor L$
therefore requires a \emph{double correction} ($x=y=1$, $a=b=0$).
Table~\ref{tab:actions} shows a sharp split by target granularity across
character SVCs and frozen Qwen3-4B/Granite-2B ridge classifiers
(Appendix~\ref{app:turns}). On coarse domain--intent targets, full waiting shows
no advantage on MultiWOZ (\stat{act-mw-gap}~pp, \stat{act-mw-ci} for Char~SVC;
Ridge gaps $\le 0$) or CrossWOZ (\stat{act-cw-gap}~pp, \stat{act-cw-ci}; Ridge
gaps $\le 0$). Requiring exact slot names flips CrossWOZ
(\stat{detail-cw-win} wins vs.\ \stat{detail-cw-loss} losses for Ridge~4B,
+33.27~pp), whereas re-scoring those identical slot-aware predictions without
slots reverts $F$ vs.\ $O$ to 357 vs.\ 363 hits.

\begin{table}[t]
\centering\begingroup\footnotesize\arrayrulecolor{ruleline}
\setlength{\tabcolsep}{3.2pt}
\begin{tabular}{@{}l l r r r r r r@{}}
\toprule
\multirow{2}{*}{\tgrp{Data}} & \multirow{2}{*}{\tgrp{Model}} & \multicolumn{3}{c}{\tgrp{No slots}} & \multicolumn{3}{c}{\tgrp{With slots}}\\
\cmidrule(lr){3-5}\cmidrule(l){6-8}
 & & \thd{$F$} & \thd{$O$} & \thd{Gain} & \thd{$F$} & \thd{$O$} & \thd{Gain}\\
\midrule
\inputtable tables/main/tab3_turns.tex
\bottomrule
\end{tabular}
\endgroup
\caption{Joint hits at turns 2--3: $F$ vs.\ $O$; Gain is $F-O$ (pp) on
\stat{act-mw-n} MultiWOZ / \stat{act-cw-n} CrossWOZ (shading: green $+$, red
$-$, darker $=$ larger).}
\label{tab:actions}
\end{table}

\paragraph{Fresh requests largely drive the slot jump.}
Both turns introduce a previously unmentioned request in
\stat{act-cw-both}/\stat{act-cw-n} CrossWOZ dialogues vs.\
\stat{act-mw-both}/\stat{act-mw-n} in MultiWOZ, and a gold request-echo oracle
solves \stat{act-cw-echo} CrossWOZ dialogues. Our confirmatory contrast prespecified before acquiring RiSAWOZ (slot-aware
minus slot-dropped $(F-O)$ on dialogues with fresh requests at both turns,
\stat{dep-rs-n}/600, vs.\ all others) replicates (38.46 vs.\ 7.64~pp for
Ridge~4B; difference \stat{dep-rs-gap}~pp, \stat{dep-rs-ci}). Yet a head seeing
\emph{only} the latest utterance already scores \stat{dep-rs-current} hits (vs.\
\stat{dep-rs-full} for $F$ and \stat{dep-rs-short} for $O$), with only
\stat{dep-rs-special}/600 solved exclusively by two full timely prefixes over
the hindsight union of eight head combinations (Table~\ref{tab:ap-depend-main}).
The slot jump thus reflects immediate echoing rather than long-range history.

\subsection{Equal-budget concentration across model scales}
\label{sec:allocation}
\begin{figure*}[t]
\centering
\includegraphics[width=\textwidth]{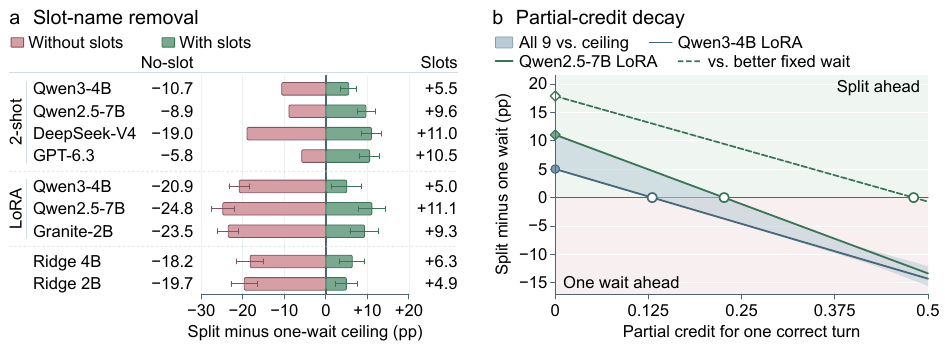}
\caption{\textbf{Scoring sensitivity on CrossWOZ (turns 4--5, the nine readers of
Table~\ref{tab:gen_tod}).} (a) Split minus the one-wait ceiling $O^+$ with and
without slot names; whiskers are 95\% CIs (not recorded for 2-shot No-Slot
gaps). (b) The same gap when one correct turn earns partial credit. The band
spans all nine readers, whose estimates cross zero at $r^*\in[0.130,0.227]$; for
Qwen2.5-7B the crossing moves to 0.481 against the better fixed single wait
(dashed).}
\label{fig:allocation}
\end{figure*}

\begin{table*}[t]
\centering\begingroup\footnotesize\arrayrulecolor{ruleline}
\setlength{\tabcolsep}{1.8pt}
\begin{tabular*}{\textwidth}{@{\extracolsep{\fill}}l l r r r c r !{\hspace{4pt}} r c r c@{}}
\toprule
\multirow{2}{*}{\tgrp{Data}} & \multirow{2}{*}{\tgrp{2-shot LLM}} & \multicolumn{2}{c}{\tgrp{Joint (\%)}} & \multicolumn{3}{c}{\tgrp{Split$-$ceiling $O^+$}} & \multicolumn{4}{c}{\tgrp{Full-schema audit (vs.\ $O^+$)}}\\
\cmidrule(lr){3-4}\cmidrule(lr){5-7}\cmidrule(l){8-11}
 & & \thd{$F$} & \thd{$O^+$} & \thd{Slots} & \thd{95\% CI} & \thd{No-Slot} & \thd{Indep.} & \thd{95\% CI} & \thd{$G(.25)$} & \thd{95\% CI}\\
\midrule
\inputtable tables/main/tab4_allocation.tex
\bottomrule
\end{tabular*}
\endgroup
\caption{Equal-wait comparison at turns 4--5 on CrossWOZ ($n=455$) and RiSAWOZ
($n=600$; joint accuracy, Split $=O^++\text{gap}$). Gaps are in pp (green:
Split leads; red: Split trails; darker $=$ larger); \emph{No-Slot} drops slot
names. \textbf{Top:} full-schema 2-shot LLMs with independent pairing
(\emph{Indep.}) and partial credit $G(0.25)$. \textbf{Bottom:} trained readers
vs.\ the deployable Selector (LoRA: max-variance count-consistent CIs; ridge: paired
bootstraps; Appendix~\ref{app:v2}).}
\label{tab:gen_tod}
\end{table*}

We next test equal-budget allocation across scales. As an analytical
concentration benchmark at one average wait per dialogue (not a deployment
policy), \emph{Split} assigns half the dialogues full waiting ($F$) and half
early commit ($D$), while $O^+=\max(D,E,L)$ bounds every per-dialogue one-wait
rule. Under multiplicative scoring ($F=xy$, $D=ab$, $E=xb$, $L=ay$), every
dialogue obeys $F+D-E-L=(x-a)(y-b)$: Split beats the average single wait
$(E+L)/2$ by $\tfrac{1}{2}(x-a)(y-b)$, whereas under additive scoring ($r=1/2$)
$F+D-E-L\equiv 0$ identically. Against $O^+$, setting $C=(F+D)/2$ gives
\begin{align}
2(C-O^+)&=(x-a)(y-b)-|E-L|\notag\\
&\quad-2\mathbf{1}\{D=1,E=L=0\},
\label{eq:budget}
\end{align}
where only double corrections contribute ($+1/2$ hit). We also compare Split
against a deployable \emph{Selector} (validation-fitted ridge picking $E$ or $L$
from pre-reply features; Appendix~\ref{app:later}) at prespecified turns 4--5
(CrossWOZ 455, RiSAWOZ 600, MultiWOZ 873; 20,000 bootstraps) across four
full-schema 2-shot LLMs, three LoRA LLMs ($r=16$), and two frozen ridge readers
(Table~\ref{tab:gen_tod}; Appendix~\ref{app:v2}).

\paragraph{Slot-exact scoring favors concentration; dropping slot names reverses it.}
On CrossWOZ, Split beats $O^+$ for all nine readers with slots (+4.92 to
+\stat{v2-gen-cw-qwen7b-gap}~pp; Table~\ref{tab:gen_tod}), whereas re-scoring
the identical predictions without slots turns all nine gaps negative
(\stat{fs-cw-gpt63-proj} to \stat{v2-gen-cw-qwen7b-proj}~pp;
Figure~\ref{fig:allocation}a). Against the deployable Selector, trained readers
likewise lead with slots (+\stat{sel-cw-ridge2b-gap} to
+\stat{sel-cw-qwen7b-gap}~pp) and flip negative without them
(\stat{sel-cw-ridge4b-ns} to \stat{sel-cw-granite2b-ns}~pp), even though full
waiting $F$ itself still beats the Selector without slots (73.6--74.3\% vs.\
63.1--70.6\% for LoRA; Table~\ref{tab:app_selector}). RiSAWOZ shows parallel reversals (all four
full-schema 2-shot readers flip negative without slots; trained readers beat
the Selector with slots and lose that lead without them), while MultiWOZ shows no ceiling gain (Table~\ref{tab:app_compact}).

\paragraph{Independent pairing reproduces the slot-exact gaps.}
Averaging over all $N^2$ cross-dialogue turn pairs removes within-dialogue
coupling while keeping each turn's hit rates. Across every CrossWOZ LLM, the
re-paired gap \emph{exceeds} the observed one (+\stat{fs-cw-qwen4b-indep} to
+\stat{v2-gen-cw-qwen7b-indep}~pp), and it recovers all four 2-shot RiSAWOZ
gaps. On Ridge~4B, within-dialogue pairing adds only \stat{ex-remainder}~pp
(\stat{ex-rci}), and \stat{ex-curr}/125 double corrections come from the latest
turn alone, pointing to per-turn hit rates rather than cross-turn reasoning.

\paragraph{Turn-level partial credit flips the ranking.}
Awarding $r\in[0,1/2]$ for one correct turn makes the gap affine,
$G(r)=(1-2r)G(0)+2rG(1/2)$. Against $O^+$, $G(1/2)\le 0$ by construction, so
the flip threshold $r^*$ is the informative statistic: $r^*\in[0.130,0.227]$
across all nine CrossWOZ readers, all negative at $r=0.25$
(Figure~\ref{fig:allocation}b; RiSAWOZ DeepSeek-V4-Pro stays
+\stat{fs-rs-dsv4-g25}~pp, \stat{fs-rs-dsv4-g25-ci}, flipping at
\stat{fs-rs-dsv4-rstar}). By contrast, multiplying per-turn Act-F1 keeps Split$-O^+$ positive for all
CrossWOZ LLMs (+2.13 to +9.34~pp; Table~\ref{tab:app_gen_tod}), showing the flip
stems from rewarding single-turn hits; against the better fixed single wait,
trained CrossWOZ readers flip at $r=0.39$--$0.48$.

\subsection{Controls and boundary cases}
A single shared-parameter Qwen3-4B LoRA masking only the current reply
reproduces CrossWOZ (+\stat{v2-shlora-cw-gap}~pp, \stat{v2-shlora-cw-ci};
No-Slot \stat{v2-shlora-cw-proj}~pp). Full slot lists shift 2-shot magnitudes
mainly on RiSAWOZ (Figure~\ref{fig:app_schema}, Table~\ref{tab:app_schema}),
and utterance deduplication preserves all CrossWOZ signs
(Table~\ref{tab:app_dedup}). Within-model structural contrasts also guard against pure memorization (in
Table~\ref{tab:gen_tod}'s CrossWOZ setup, slot removal flips every positive gap
negative on identical outputs, independent re-pairing recovers the gaps, and
LLMs match unseen slot combinations; Appendix~\ref{app:v2}). Two boundary cases qualify the deployable reversal
(Table~\ref{tab:app_selector}): against the better \emph{fixed} single wait on
CrossWOZ, trained No-Slot gaps shrink to noise (\stat{ex-fix-lo} to
\stat{ex-fix-hi}~pp), and 35-slot 2-shot readers do not trail significantly
without slots on CrossWOZ while splitting on RiSAWOZ (+8.00 vs.\ $-$5.92~pp).
Under \textbf{Gate~2}, scoring granularity governs whether concentration beats
per-dialogue waiting.

\section{Boundary III: User repair in closed loop}
\label{sec:sim}
Static replay cannot reveal whether a user later repairs a premature action. To
test \textbf{Gate~3} (\textbf{RQ3}), we evaluate all 500 CrossWOZ test goals in
ConvLab-2 \citep{crosswoz,convlab2}, where completion by turn 15 requires every
goal constraint and request to be satisfied under the symbolic verifier. The
deployable one-wait baseline is an adaptive \emph{Gate} policy, a two-stage
ridge rule over pre-reply state fitted on validation goals for each user
regime. Holding policy weights and the verifier fixed within ConvLab-2, our
\emph{Causal Patience Audit} intervenes on the simulated user along three axes:
(i) a \emph{slot re-ask cap} $R\in\{\infty,2,1,0\}$, (ii) a \emph{frustration
hang-up} $P\in\{\infty,4,3,2\}$, and (iii) \emph{window suppression} at turns 4--5 ($p_{\text{win}}\in\{1,0.5,0\}$).

\begin{figure*}[t]
\centering
\includegraphics[width=\textwidth]{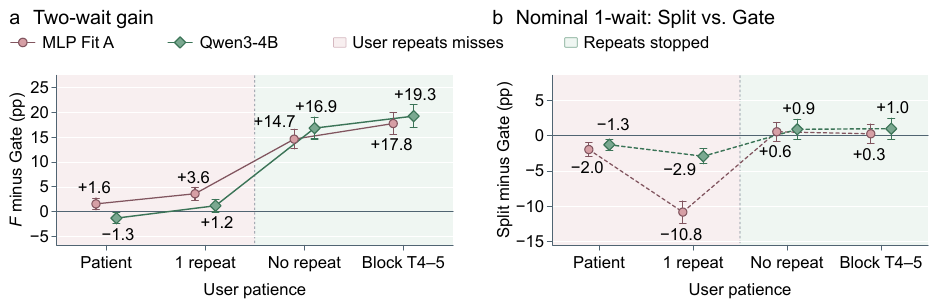}
\caption{\textbf{Causal Patience Audit in closed-loop CrossWOZ (500 goals
$\times$ 8 seeds = 4,000 rollouts/regime, 95\% goal-clustered CIs).} (a)
$F-\mathrm{Gate}$ finish gain rises as repeats are curbed. (b) Split$-$Gate is
significantly negative under patient users and $R=1$ for both plotted policies
(Qwen3-4B \stat{cl-qwen-pat-spg}/\stat{cl-qwen-r1-spg}~pp; MLP Fit~A
\stat{cl-a-pat-spg}/\stat{cl-a-r1-spg}~pp), with 95\% CIs including zero once
repeats stop for both separate and shared Qwen3-4B
(Table~\ref{tab:app_shared_closed}).}
\label{fig:recovery}
\end{figure*}

\paragraph{Repair governs what a second wait adds.}
We deploy early and timely Qwen3-4B-Instruct LoRA policies (42,346 training
turns; timely F1 \stat{v2-llm-rec-timely-f1}\%) with ConvLab-2's lexicalizer (8 paired seeds/goal; 4,000 rollouts/regime). Suppressing repeats lowers
completion under \emph{both} policies, yet asymmetrically
(Table~\ref{tab:patience}): from $R=\infty$ to $p_{\text{win}}=0$, full waiting
$F$ drops only 3.25~pp (\stat{cl-qwen-pat-F}\% $\to$ \stat{cl-qwen-w0-F}\%),
whereas regime-refitted Gate plunges 23.85~pp (\stat{cl-qwen-pat-Gate}\% $\to$
\stat{cl-qwen-w0-Gate}\%) as turn-4 repair under $D$ collapses
(\stat{cl-qwen-pat-drep}\% repeated; \stat{cl-qwen-pat-dev15}\% $\to$
\stat{cl-qwen-w0-dev15}\% covered). Gate's decline drives $F-\mathrm{Gate}$ from
\stat{cl-qwen-pat-fg}~pp (\stat{cl-qwen-pat-fg-ci};
$F{-}D=\stat{cl-qwen-pat-fd}$) through intermediate caps
(\stat{cl-qwen-r1-fg}--\stat{cl-qwen-r0-fg}) to +\stat{cl-qwen-w0-fg}~pp
(\stat{cl-qwen-w0-fg-ci}; holding turn~4 fixed, $F-E$ similarly shifts from
$-$0.95 to +20.05~pp, Table~\ref{tab:app_gate}). Both MLPs (Fits~A/B, $K=2$:
\stat{cl-a-pat-fg}/\stat{cl-b-pat-fg} $\to$
\stat{cl-a-w0-fg}/\stat{cl-b-w0-fg}~pp) and a reply-masked shared Qwen3-4B LoRA (timely F1 \stat{sh-rec-t-f1}\%, 0.0\%
closed-loop empty) match this curve (shared $F-\mathrm{Gate}$:
\stat{sh-pat-fg} $\to$ +\stat{sh-w0-fg}~pp, $F{-}D$: \stat{sh-pat-fd} $\to$
+\stat{sh-w0-fd}~pp; Tables~\ref{tab:app_shared_closed}--\ref{tab:app_cross_diag}).
Under patient users, MLP gains decay from \stat{ex-by-six-A-2}/\stat{ex-by-six-B-2}
(turn~6) to \stat{cl-a-pat-fg}/\stat{cl-b-pat-fg}~pp (turn~15), and a zero-shot
LLM user mirrors the repeat drop (Appendix~\ref{app:v2}).

\begin{table*}[t]
\centering\begingroup\footnotesize\arrayrulecolor{ruleline}
\setlength{\tabcolsep}{2.2pt}
\begin{tabular*}{\textwidth}{@{\extracolsep{\fill}}l l r r r c r r r@{}}
\toprule
\multirow{2}{*}{\tgrp{Policy}} & \multirow{2}{*}{\tgrp{User regime}} & \multicolumn{2}{c}{\tgrp{Finish (\%)}} & \multicolumn{2}{c}{\tgrp{$F{-}\mathrm{Gate}$, finish}} & \multicolumn{1}{c}{\tgrp{$F{-}\mathrm{Gate}$}} & \multicolumn{1}{c}{\tgrp{Split$-$Gate}} & \multicolumn{1}{c}{\tgrp{Repair}}\\
\cmidrule(lr){3-4}\cmidrule(lr){5-6}\cmidrule(lr){7-7}\cmidrule(lr){8-8}\cmidrule(l){9-9}
 & & \thd{$F$} & \thd{Gate} & \thd{pp} & \thd{95\% CI} & \thd{$\Delta$Slot} & \thd{Finish} & \thd{T4 T15}\\
\midrule
\inputtable tables/main/tab5_patience.tex
\bottomrule
\end{tabular*}
\endgroup
\caption{Causal Patience Audit (500 goals $\times$ 8 paired seeds = 4,000
rollouts/regime; top: Qwen3-4B; bottom: MLP Fits~A/B, $K=2$; pp). MLP finish,
CIs, and repair show Fit~A; paired entries show A~/~B. $\Delta$Slot: slot gain;
$^{*}$: 95\% CI excludes zero; T4 T15: turn-4 cover by turn 15 under $D$.
Shading: green $+$, red $-$, blue repair (darker $=$ larger).}
\label{tab:patience}
\end{table*}

\paragraph{Full completion amplifies the gain.}
In Table~\ref{tab:patience}'s $2\times 2$ contrast for Qwen3-4B, blocking
repeats widens the $F-\mathrm{Gate}$ finish gap from \stat{cl-qwen-pat-fg} to
+\stat{cl-qwen-w0-fg}~pp, whereas the slot-fill gap moves only from
\stat{cl-qwen-pat-slot} to +\stat{cl-qwen-w0-slot}~pp
(\stat{cl-qwen-w0-slot-ci}; MLPs \stat{cl-a-w0-slot}/\stat{cl-b-w0-slot}~pp).
Under $D$, average slot fill is \stat{cl-qwen-pat-slotD}\% at $R=\infty$ and
\stat{cl-qwen-r0-slotD}\% at $R=0$ while finish drops
\stat{cl-qwen-pat-D}\%~$\to$~\stat{cl-qwen-r0-D}\%, as later turns fill other subgoals while unrecovered window misses block finish.

\paragraph{Concentration brings little net gain.}
Split and Gate share a nominal $\le 1$-wait budget, though realized waits differ
(at $R=\infty$, Split spends \stat{cl-qwen-pat-uS} vs.\ \stat{cl-qwen-pat-uG}
waits yet trails Gate; Table~\ref{tab:app_welfare}). For Qwen3-4B, Split$-$Gate
is significantly negative at $R=\infty$ (\stat{cl-qwen-pat-spg}), $R=1$
(\stat{cl-qwen-r1-spg}), and $P=2$, significantly positive only at
$p_{\text{win}}=0.5$ (+\stat{sep-w5-spg}), with 95\% CIs including zero once
repeats stop (+\stat{cl-qwen-r0-spg}/+\stat{cl-qwen-w0-spg}~pp;
Figure~\ref{fig:recovery}b). Shared LoRA matches this, with slot Split$-$Gate
negative in all 12 Qwen3-4B regimes (10 significant;
Table~\ref{tab:app_shared_closed}). Across 18 MLP regimes ($K=2$), Split trails
significantly in \stat{spg-k2-worse} (wins in \stat{spg-k2-better}) and loses
significantly on slots in \stat{spg-k2-slot-worse}/18 (Cut: \stat{spg-cut-worse}
worse, \stat{spg-cut-better} better by 95\% CI, up to \stat{spg-cut-max}~pp;
never better on slots; Table~\ref{tab:app_split}).

\paragraph{Concentration opens a wide between-arm gap.}
At $R=0$, $F$ finishes \stat{cl-qwen-r0-F}\% vs.\ \stat{cl-qwen-r0-D}\% for
$D$, a \stat{cl-qwen-r0-fd}~pp between-arm gap (\stat{cl-qwen-w0-fd}~pp at
$p_{\text{win}}=0$; \stat{sh-r0-fd}--\stat{sh-w0-fd} shared). Gate grants
\stat{cl-qwen-r0-one}\% one wait (\stat{cl-qwen-r0-Gate}\% finish), though its
$D/E/L$ groups vary (15.3/33.5/17.2\%; Table~\ref{tab:app_gate}).

\paragraph{Latency utility.}
Under $U(\lambda)=\text{Success}-\lambda\cdot\text{RealizedWaits}$
(Figure~\ref{fig:app_utility}, Table~\ref{tab:app_welfare}), a second wait
never breaks even at $R=\infty$ ($F<\mathrm{Gate}$ at $\lambda=0$; extrapolated
break-even \stat{cl-qwen-pat-be}~pp/wait, \stat{cl-qwen-pat-be-ci}), yet stays optimal up
to 19.21 ($R=0$) and 21.50~pp/wait ($p_{\text{win}}=0$).

\section{Related work}
\label{sec:related}
\paragraph{Turn-taking and proactive clarification.}
Turn-taking \citep{sacks1974,skantze2021,turngpt,vap2022}, incremental
processing \citep{schlangen2011}, full-duplex Moshi \citep{moshi2024}, and
Predict-then-Decide \citep{lin2021predict} optimize \emph{when} to speak or
wait. Proactive clarification asks under ambiguity
\citep{deng2023proactive,clam2023,stargate2024,zhang2025clarify,li2025eliciting},
weighing utility vs.\ effort \citep{voicom}, timing questions \citep{timing},
or targeting decision-relevant information \citep{li2026cigask,decisions}. In \emph{Wait-vs.-Delay}, the reply arrives either way; only pre-reply
commitment differs.

\paragraph{Stopping, speculation, and evaluation.}
Stopping, sequential analysis, and information-value work (\textsc{GuessWhat?!}
\citep{guesswhat,strub2017guesswhat,asknomore,jointstop};
\citealp{wald1945sprt,blackwell,howard1966voi,damaschke}) models when to gather
or compare observations. Online
parsing invokes predicted calls mid-utterance \citep{onlineparse}, while
speculative decoding \citep{leviathan2023speculative} and Speculative Actions
\citep{specactions} verify draft tokens or tentative actions before commitment;
our pruning commits early without rollback when replies agree. TOD and tool
benchmarks
\citep{young2013pomdp,schatzmann2007agenda,convlab2,taskinter,dialogoff,hudecek2023tod,ulmer2024selftalk,yao2025taubench}
document multi-turn collapse \citep{laban2026lost} and difficult-user drops
\citep{shim2026noncollab,he2026impatient}; we vary re-ask caps, hang-ups, and
window repeats to isolate when repair erases \emph{relative} wait gain.

\section{Conclusion}
\label{sec:conclusion}
We audited \emph{Wait-vs.-Delay}, where early commitment delays rather than
discards a reply; across three testbeds, waiting helps more narrowly than
replay suggests. Reply invariance (\textbf{Gate~1}) makes many waits redundant;
scoring granularity (\textbf{Gate~2}) inflates all-or-nothing gains and favors
concentration, whereas turn-level partial credit or coarser targets flip it; and patient repair (\textbf{Gate~3}) absorbs early misses, while
concentration never significantly improves slot fill yet widens between-arm
gaps.

\paragraph{Audit guidelines.}
Audits should (1)~report \emph{reply invariance}, (2)~test \emph{deployable}
rivals under turn-level partial credit or coarser targets, (3)~audit
\emph{closed-loop patience}, and (4)~report \emph{between-arm gaps}.

\clearpage
\section*{Limitations}
\paragraph{Modality and real-time latency.}
Although full-duplex voice and streaming computer-use agents motivate the
wait-vs.-delay trade-off, our controlled experiments audit text and symbolic
dialogue benchmarks rather than live audio or desktop GUI streams, human
perceptual wait tolerance, or the compute cost of parallel speculative rollouts
(decoding latencies are reported in Appendix~\ref{app:v2}). Extending our audit
to multimodal streaming environments with real-time user interruption is left
for future work.

\paragraph{Benchmark vintage and structured targets.}
We intentionally select established public corpora because auditing our three
gates requires finite reply spaces, multi-granularity labels, and modular user
simulators. While prior pretraining exposure cannot be ruled out for frontier
LLMs, our conclusions rest on within-model structural contrasts rather than
absolute accuracy. In addition, \textsc{GuessWhat?!} uses object metadata rather
than raw pixels, and our TOD audits score canonical slot-level dialogue acts
rather than open-ended responses, where multiple pragmatic surface forms may be
acceptable.

\paragraph{Simulator fidelity and human patience.}
Our causal patience sweep intervenes directly on ConvLab-2's symbolic CrossWOZ
simulator, so its causal claims hold within that simulator across our MLP and
Qwen3-4B policies. A zero-shot Qwen2.5-Coder-7B user simulator
(Appendix~\ref{app:v2}) replicates the drop in missed-request repetition, but
rarely clears ConvLab-2's strict multi-subgoal verifier without user
fine-tuning; human-in-the-loop studies are needed to calibrate real-world
user patience across domains.

\paragraph{Statistical inference and modeling assumptions.}
Bootstrap intervals condition on trained models and fixed splits, and shared
dialogues across turn windows preclude treating windows as independent draws.
For LoRA readers, the log-probability confidence Selector uses count-consistent LP bounds
(complemented by a separate robustness check using an exact paired bootstrap on
a pre-reply text Selector in Appendix~\ref{app:v2}) and is omitted for frontier and full-schema 2-shot runs.
Our noisy-reply search model (\S\ref{sec:brief}) further assumes uniform priors
over small binary tables and individually elicited Circa replies; prespecified
vs.\ exploratory splits are recorded in Appendix~\ref{app:resources}.

\section*{Ethical considerations}
All experiments use established public research benchmarks
(\textsc{GuessWhat?!}, MultiWOZ~2.1, CrossWOZ, RiSAWOZ, UCI Zoo, UCI
Flags, AwA2, Circa) without collecting new human subjects data or
inferring personal traits. We release code and numerical evaluation
packets without redistributing upstream dialogue text, images, or model
weights (licensing details in Appendix~\ref{app:resources}). Because early commitments can ignore critical user corrections or allocate wait
budgets unevenly across users, deployed systems should enforce safety checks,
audits of outcome disparities across allocation arms, and fallback recovery mechanisms before deploying
selective waiting to end users.

\section*{Acknowledgements}
In accordance with ACL/ARR policy, we note that generative AI tools were used
for coding and language-editing assistance under author direction. All
experimental designs, code, statistical analyses, citations, and claims were
developed and verified by the authors, who take full responsibility for the
manuscript.

\bibliography{references}

\clearpage
\appendix
\setcounter{figure}{0}
\setcounter{table}{0}
\renewcommand{\thefigure}{A\arabic{figure}}
\renewcommand{\thetable}{A\arabic{table}}
\renewcommand{\topfraction}{0.92}
\renewcommand{\dbltopfraction}{0.92}
\renewcommand{\textfraction}{0.05}
\renewcommand{\floatpagefraction}{0.65}
\renewcommand{\dblfloatpagefraction}{0.65}
\setcounter{dbltopnumber}{3}
\setcounter{totalnumber}{5}
\section{Stopping policies and object recovery}
\label{app:games}

This appendix details the \textsc{GuessWhat?!} data splits, the 192-d GRU
reference guesser, and the shared stopping-policy and wait-pruning evaluation
pipeline used in \S\ref{sec:games}; training details for the primary LoRA
Qwen3-4B reader appear in Appendix~\ref{app:v2}.

\paragraph{Data splits and image overlap.}
From the released 108,860 / 23,305 / 23,115 train / validation / test games, we
retain complete games with a valid target in the candidate list and recorded
question--answer exchanges across the first three turns (excluding 3,977
ineligible and 1,395 incomplete test games, leaving 17,743 test games: 16,001
human successes and 1,742 failures; restoring incomplete games shifts Fit~A's
primary gap only from $-0.121$ to $-0.123$~pp). The intended object is always
the label, without using human-success flags or future lengths. Because 14,985
image IDs overlap between train and test (5,199 between validation and test),
we pair the official splits (Fits~A and~B) with a strict \emph{Disjoint} split
that removes all validation/test images from training and all test images from
validation, refitting vocabulary, model, and policies on the unchanged test set
(Table~\ref{tab:ap-guess-models}).

\begin{table*}[tbp]
\centering\small
\setlength{\tabcolsep}{3pt}
\begin{tabular*}{\textwidth}{@{\extracolsep{\fill}}lrrrrrrrrrr@{}}
\toprule
\tgrp{Fit} & \tgrp{Train} & \tgrp{Valid} & \tgrp{Test} & \tgrp{Params} & \tgrp{Steps} & \tgrp{Epoch} & \tgrp{One} & \tgrp{Two} & \tgrp{Three} & \tgrp{Changed}\\
\midrule
\inputtable tables/appendix/guess-models.tex
\bottomrule
\end{tabular*}
\caption{Games and guesser training. The last three accuracy columns use the stated number of complete exchanges (\%). Epoch identifies the selected checkpoint. Changed counts validation hit indicators that differ between direct and expanded scoring of answer alternatives.}
\label{tab:ap-guess-models}
\end{table*}

\paragraph{GRU reference guesser.}
Questions are lowercased and tokenized into words and punctuation, encoded by a
192-d GRU over 96-d word embeddings and combined with 32-d answer embeddings.
Each candidate object is represented by a 64-d category embedding and 18
normalized bounding-box, relative-offset, and count features (no pixels, human
IDs, or object IDs), scored against the dialogue state by a shared MLP with
deterministic tie-breaking after a seeded shuffle. Models minimize mean
cross-entropy across all three prefixes using AdamW ($\text{lr}=0.002$ with
cosine decay over 16 epochs, weight decay 0.01, gradient norm clip 5, fusion
dropout 0.15, batch size 256; seeds 2026121806 for A/Disjoint and 2026121807
for B), selecting the earliest epoch with highest mean validation accuracy.

\paragraph{Stopping policies and matched-length matching.}
For the compact flag interface, we solve stopping by exact backward induction
over cells indexed by two flags and two answers, collapsing over the current
answer under early commitment (backing off to the stage's unconditional action
for unseen validation states and preferring $E$ over $L$ in ties;
Table~\ref{tab:ap-guess-primary}). In Fit~A, continuation advantages are
positive across all three answers in both initial states, zeroing Eq.~\ref{eq:stop}
(Table~\ref{tab:ap-guess-branches}), whereas Disjoint exhibits one slightly
negative branch ($0.004$~pp optimal gap despite a negative fitted comparison).
For richer policies, early decisions observe object count, question length, and
per-answer confidence summaries (top probabilities, margins, entropy, and
cross-reply agreement), plus stage-2 deltas; timely decisions add the realized
answer and its summaries. We fit continuation value via histogram gradient
boosting (80 iterations, max depth 3, 7 leaves, $\text{lr}=0.08$, min leaf size
60, $\ell_2=1$, seed 106), using held-out validation picture folds for stage-1
targets and the $E/L$ selector across costs
$c \in \{0, 0.025, 0.05, 0.075, 0.10, 0.15, 0.20\}$ (simultaneous
21-comparison bootstrap band multiplier \stat{gw-band}; e.g., $0.306$~pp,
$[-0.086, 0.698]$ for A at $c=0.075$). To compare policies at equal expected
length, we evaluate the upper convex hull of singletons and pairs from the
competing library ($\{E, L, D\}$, their fitted selector across costs, and fixed
horizons) at the test mean length of the validation-selected $F$ mixture,
recomputing both length and frontier on each picture-clustered bootstrap draw
(Table~\ref{tab:ap-guess-matched}).

\begin{table*}[tbp]
\centering\small
\setlength{\tabcolsep}{1.8pt}
\begin{tabular*}{\textwidth}{@{\extracolsep{\fill}}lrrrrrrrr@{}}
\toprule
\tgrp{Fit} & \tgrp{$F$} & \tgrp{One$^*$} & \tgrp{Primary} & \tgrp{95\% interval} & \tgrp{Fitted} & \tgrp{95\% interval} & \tgrp{Rich} & \tgrp{95\% interval}\\
\midrule
\inputtable tables/appendix/guess-primary.tex
\bottomrule
\end{tabular*}
\caption{Utility in points, $100$ times mean payoff, at cost 0.05. The primary gap subtracts a test-optimal single wait from validation-fitted $F$ for the flag interface. Fitted compares two validation policies. Rich compares the learned policies using confidence features. Intervals here are pointwise.}
\label{tab:ap-guess-primary}
\end{table*}

\begin{table*}[tbp]
\centering\small
\setlength{\tabcolsep}{2.1pt}
\begin{tabular*}{\textwidth}{@{\extracolsep{\fill}}lrrrrrrrr@{}}
\toprule
\tgrp{Fit} & \tgrp{Flag} & \tgrp{Yes} & \tgrp{No} & \tgrp{N/A} & \tgrp{Continue} & \tgrp{Stop} & \tgrp{Survive} & \tgrp{Gain}\\
\midrule
\inputtable tables/appendix/guess-branches.tex
\bottomrule
\end{tabular*}
\caption{Terms of Eq.~\ref{eq:stop} at cost 0.05. Each entry is weighted by its fraction of all games, in payoff points. The three answer columns give signed continuation advantages. Continue, Stop and Survive are the three nonnegative terms in the minimum. Sum only the last column over the two flags.}
\label{tab:ap-guess-branches}
\end{table*}

\begin{table*}[tbp]
\centering\small
\setlength{\tabcolsep}{3pt}
\begin{tabular*}{\textwidth}{@{\extracolsep{\fill}}lrrrrrrrr@{}}
\toprule
\tgrp{Fit} & \tgrp{Length} & \tgrp{Fixed} & \tgrp{$D$} & \tgrp{One} & \tgrp{One+} & \tgrp{$F$} & \tgrp{Gap} & \tgrp{95\% interval}\\
\midrule
\inputtable tables/appendix/guess-matched.tex
\bottomrule
\end{tabular*}
\caption{Accuracy at the realized mean length of the validation mixture (\%). Competitors can optimize on test up to this length. One+ adds substitutions to the initial library One. The gap subtracts One+ from $F$ and can differ from the difference of rounded entries.}
\label{tab:ap-guess-matched}
\end{table*}

\paragraph{Wait pruning and gain-retention diagnostics.}
Exact counterfactual pruning checks stopping agreement across all three reply
symbols (\texttt{Yes}, \texttt{No}, \texttt{N/A}), guaranteeing identical
stopping times and predictions game by game (Table~\ref{tab:ap-guess-waits});
checking only \texttt{Yes}/\texttt{No} lowers Fit~A's waits to 0.708/game but
alters stopping in 0.397\% of games. The expanded one-wait library (One+)
substitutes a majority or early decision when a second disagreement arises.
Denoting fixed-length, delayed, expanded one-wait, and full-wait accuracies at
$F$'s question budget by $A_0, A_D, A_+, A_F$, we report the retained gain
ratios $(A_D-A_0)/(A_F-A_0)$, $(A_+-A_0)/(A_F-A_0)$, and
$(A_+-A_D)/(A_F-A_D)$ recomputed per bootstrap draw (Table~\ref{tab:retained}),
alongside an unaligned validation-only mixture comparison
(Table~\ref{tab:valgames}).

\begin{table*}[tbp]
\centering\small
\setlength{\tabcolsep}{3pt}
\begin{tabular*}{\textwidth}{@{\extracolsep{\fill}}lrrrrrrr@{}}
\toprule
\tgrp{Fit} & \tgrp{Reached} & \tgrp{Needed} & \tgrp{Zero} & \tgrp{One} & \tgrp{Two} & \tgrp{Two Y/N} & \tgrp{Saved}\\
\midrule
\inputtable tables/appendix/guess-waits.tex
\bottomrule
\end{tabular*}
\caption{Exact implementation of the selected mixture. Reached and Needed are mean decisions and waits per game. Zero, One and Two are percentages of games. Two Y/N counts games where yes and no alone give different decisions at both reached gates. Saved is the percentage of original waits eliminated.}
\label{tab:ap-guess-waits}
\end{table*}

\begin{table*}[tbp]
\centering\small
\setlength{\tabcolsep}{2.5pt}
\begin{tabular*}{\textwidth}{@{\extracolsep{\fill}}lrrrrrrr@{}}
\toprule
\tgrp{Fit} & \tgrp{Questions} & \tgrp{Accuracy} & \tgrp{Gain} & \tgrp{$\Delta$ questions} & \tgrp{95\% interval} & \tgrp{$\Delta$ accuracy} & \tgrp{95\% interval}\\
\midrule
\inputtable tables/appendix/robustness-games.tex
\bottomrule
\end{tabular*}
\caption{Validation-only mixture selection for both sides. Questions and accuracy (\%) describe One,
the original one-wait library. Gain subtracts the test fixed-length frontier at One's realized length.
Each $\Delta$ subtracts One from $F$, leaving each at its actual length. Accuracy differences are in points.}
\label{tab:valgames}
\end{table*}

\begin{table*}[tbp]
\centering\small
\setlength{\tabcolsep}{2.5pt}
\begin{tabular*}{\textwidth}{@{\extracolsep{\fill}}lrrrrrr@{}}
\toprule
\tgrp{Fit} & \tgrp{$D$ over Fixed} & \tgrp{95\% interval} & \tgrp{One+ over Fixed} & \tgrp{95\% interval} & \tgrp{One+ over $D$} & \tgrp{95\% interval}\\
\midrule
\inputtable tables/appendix/robustness-retained.tex
\bottomrule
\end{tabular*}
\caption{Percentage of $F$'s improvement retained relative to each named reference. The first two columns
of estimates use fixed lengths as the reference. The third uses delayed stopping.}
\label{tab:retained}
\end{table*}
\FloatBarrier
\section{Recorded service dialogues}
\label{app:turns}

This appendix documents the turns~2--3 diagnostic setup in \S4.1 across
MultiWOZ~2.1, CrossWOZ, and RiSAWOZ (autoregressive LLM evaluations for
turns~4--5 appear in Appendix~E).

\paragraph{Data splits, inputs, and label definitions.}
Each exchange comprises a user utterance followed by a system utterance, and we
retain dialogues with at least three complete exchanges: 8,193 / 997 / 991
train / validation / test dialogues in MultiWOZ~2.1 (245 / 3 / 9 excluded),
4,983 / 497 / 499 in CrossWOZ (29 / 3 / 1 excluded), and 9,996 / 600 / 600 in
RiSAWOZ (4 / 0 / 0 excluded). For MultiWOZ, 15 missing inline system
annotations across four training and one validation dialogue are recovered from
the release's separate system-act file (no test dialogues require this
fallback). Denoting the first exchange by $H$, the next two user turns by
$X, Y$, and the intervening system utterance by $S$, the four inputs for
$(a, x, b, y)$ are $H$, $(H, X)$, $(H, X, S)$, and $(H, X, S, Y)$, so an early
decision without $X$ still observes $X$ at the next turn. Separate heads are
fitted per input view and label granularity to adapt to missing replies, so
comparisons condition on those learned mappings.

Each target class is the sorted set of lowercased system-act tuples, dropping
slot values and duplicates (for MultiWOZ, splitting the act key into domain and
intent with slot names from its value list, using a placeholder when empty; for
CrossWOZ and RiSAWOZ, using the annotated domain, act, and slot fields). We
score coarse domain--intent pairs, slot-aware triples, and pairs obtained by
projecting predicted triples; no dialogue acts enter the text prompts. Because
whole-set classifiers cannot emit unseen label sets, training coverage bounds
predictability: at turns~2 and~3, 804 and 811 of 991 MultiWOZ test triple sets
appear in training (983 and 975 for pairs), versus 482 and 478 of 499 in
CrossWOZ (499 and 497 for pairs).

\paragraph{Models and uncertainty estimation.}
The sparse baseline (Char~SVC) normalizes case and whitespace, extracts
position-specific character $2$--$5$-grams ($\text{df} \ge 2$, up to 80,000
features ranked by training frequency) with unit-normalized smoothed TF--IDF,
and fits an $\ell_2$-regularized linear SVC with squared hinge loss selecting
$C \in \{0.5, 2, 8\}$ by single-decision validation accuracy (preferring
smaller $C$ on ties). The contextual baselines freeze Qwen3-4B-Instruct-2507
and Granite-3.3-2B-Instruct with a single chat prompt (\emph{``Consider this
conversation between a user and a service assistant''}, one speaker-prefixed
line per turn in the original language, followed by \emph{``Describe the next
action the assistant will take''}; current-only heads see only the latest user
turn; maximum length 722 tokens, within the 1,024-token limit). We extract the
final-token last hidden state, subtract the training mean, unit-normalize each
row, and solve one-hot kernel ridge regression with an unpenalized intercept
and centered quadratic kernel $K(u,v) = (1 + u^\top v)^2 - 1$ via
double-precision Cholesky, choosing the penalty from $\{0.1, 1, 10\}$ on
validation accuracy (breaking class ties lexicographically). Because these
backbones differ beyond parameter count, cross-model differences do not isolate
a pure scale effect.

Uncertainty is estimated via 20,000 paired dialogue-level bootstrap resamples
conditioned on the fitted heads. For the two primary Char~SVC domain--intent
tests, we report 97.5\% percentile intervals and Holm-adjusted two-sided
binomial tests on discordant outcomes (Table~\ref{tab:ap-turns-actions}); all
other intervals are 95\%, using stratified resampling with fixed group counts
for the new-request contrast.

\begin{table*}[tbp]
\centering\small
\setlength{\tabcolsep}{1.8pt}
\begin{tabular*}{\textwidth}{@{\extracolsep{\fill}}llrrrrrrrrrrr@{}}
\toprule
\tgrp{Data} & \tgrp{Fit} & \tgrp{$a$} & \tgrp{$x$} & \tgrp{$b$} & \tgrp{$y$} & \tgrp{$F$} & \tgrp{$O$} & \tgrp{Wins} & \tgrp{Losses} & \tgrp{Gap} & \tgrp{Interval} & \tgrp{$p$}\\
\midrule
\inputtable tables/appendix/turns-actions.tex
\bottomrule
\end{tabular*}
\caption{Domain--intent predictions at exchanges two and three. The first four counts are marginal hits. Wins and losses compare joint $F$ with $O=E\lor L$. Point differences use the test dialogue count. Intervals are 97.5\% for the two primary Char tests and 95\% otherwise. The two exact paired tests use Holm adjustment.}
\label{tab:ap-turns-actions}
\end{table*}

\paragraph{New-request and request-echo diagnostics.}
To test what drives the slot-aware jump, we flag an annotated user
\texttt{Request} field (domain and slot) as \emph{new} if it has not appeared
in any preceding turn by either speaker (a gold-annotation diagnostic
unavailable to text heads; Table~\ref{tab:ap-depend-effect}). In CrossWOZ, 994
of 1,041 new requested fields across turns~2--3 are addressed immediately by
the system, compared with 386 of 536 in MultiWOZ. As a retrospective echo
oracle, mapping each gold user request set directly to the corresponding system
inform acts solves 276 of 499 CrossWOZ dialogues on both turns; within those
276 cases, Ridge~4B records 148 wins and 1 loss against $O$, versus 22 wins and
3 losses on the remaining 223 dialogues.

\begin{table*}[tbp]
\centering\small
\setlength{\tabcolsep}{3pt}
\begin{tabular*}{\textwidth}{@{\extracolsep{\fill}}llrrrrr@{}}
\toprule
\tgrp{Corpus} & \tgrp{Fit} & \tgrp{Two new} & \tgrp{Effect, two} & \tgrp{Effect, rest} & \tgrp{Contrast} & \tgrp{95\% interval}\\
\midrule
\inputtable tables/appendix/depend-effect.tex
\bottomrule
\end{tabular*}
\caption{Effect of requiring slots on the $F-O$ gap for the same fine predictions. Two new counts dialogues with a new Request field at both turns. Contrast subtracts the remaining dialogues. We specified the RiSAWOZ 4B comparison before obtaining that corpus. The MultiWOZ subgroup has only 17 dialogues.}
\label{tab:ap-depend-effect}
\end{table*}

\paragraph{History necessity and train--test overlap.}
Table~\ref{tab:ap-depend-main} compares full timely prefixes against all eight
combinations of timely, early, and latest-message-only heads (where a
latest-message head still uses that turn's wait), confirming that immediate
utterance echoing accounts for most slot-exact hits. Finally, as an exact-match
overlap check, removing test dialogues whose current user message or full
second timely prefix appears verbatim (after normalization) at the same turn
in training leaves 896 MultiWOZ and 403 CrossWOZ dialogues, where Ridge~4B's
domain--intent $F - O$ gaps remain negative ($-0.33$ and $-1.49$~pp).

\begin{table*}[tbp]
\centering\small
\setlength{\tabcolsep}{3pt}
\begin{tabular*}{\textwidth}{@{\extracolsep{\fill}}llrrrrr@{}}
\toprule
\tgrp{Corpus} & \tgrp{Fit} & \tgrp{$F$} & \tgrp{$O$} & \tgrp{Both current} & \tgrp{Exclusive wins} & \tgrp{Losses}\\
\midrule
\inputtable tables/appendix/depend-main.tex
\bottomrule
\end{tabular*}
\caption{Joint triple-set hits in exchanges two and three. Current uses only the latest message. Exclusive wins and losses compare $F$ with the per-dialogue union of all eight other combinations of timely, early and current-only heads. That union allows two waits.}
\label{tab:ap-depend-main}
\end{table*}

\section{Allocating waits across dialogues}
\label{app:later}

This appendix details the turns~4--5 equal-budget allocation protocol,
learned allocators, and post-hoc re-scoring diagnostics for the frozen ridge
readers in \S4.2 (corresponding generative LLM setups appear in
Appendix~\ref{app:v2}).

\paragraph{Later window and exact equal-budget averaging.}
Using the same head families as Appendix~\ref{app:turns} conditioned on the
first three exchanges, we predict the next two system acts before and after the
fourth and fifth user turns. Eligible train / validation / test counts are
6,397 / 892 / 873 (MultiWOZ~2.1), 4,505 / 449 / 455 (CrossWOZ), and
9,322 / 560 / 600 (RiSAWOZ). In MultiWOZ, the release's separate system-act
file supplies missing inline fields for two training and one validation
dialogue, while one training dialogue missing both sources is excluded (no test
fields are missing). Because the turns~2--3 results informed this window and
dialogues can appear in both windows with distinct decisions and labels, windows
are not independent draws.

For $N$ test dialogues, Split budgets exactly $N$ waits in expectation. When
$N$ is odd, one uniformly chosen dialogue receives the validation-selected
better fixed single wait (breaking ties toward the first turn, with test
indicator $J_i$), yielding expected per-dialogue score
$C_i + \frac{N \bmod 2}{N}(J_i - C_i)$ where $C_i = (F_i + D_i)/2$. Because
$O^+$ bounds every per-dialogue rule using at most one wait, a positive
$\text{Split} - O^+$ gap guarantees an expected advantage over every such rule
(though not on every single finite random draw); on CrossWOZ Ridge~4B, Split
exceeds the better fixed single wait by $[8.33, 13.93]$~pp (95\% bootstrap CI).

\paragraph{Observable prefix features and budget allocation.}
To construct deployable pre-reply allocators (Table~\ref{tab:ap-later-learned}),
we extract five features from the first early forecast available before the
fourth user turn: top score, top-two margin, largest absolute score, sum of
squared scores, and prefix length. After standardizing using validation
moments, appending all squares and pairwise products, and standardizing again,
we regress the four joint hit indicators $(D, E, L, F)$ on these features on
validation data using unit ridge penalty ($\lambda = 1$) and an unpenalized
intercept. The deployable single-wait \emph{Selector} (\texttt{Single}) picks
the higher-scoring arm in $\{E, L\}$ per dialogue, whereas \emph{Margin}
assigns both waits to the half of dialogues with the smallest first early
margins.

\begin{table*}[tbp]
\centering\small
\setlength{\tabcolsep}{3pt}
\begin{tabular*}{\textwidth}{@{\extracolsep{\fill}}lllrrrrrrrr@{}}
\toprule
\tgrp{Data} & \tgrp{Fit} & \tgrp{Target} & \tgrp{Split} & \tgrp{Margin} & \tgrp{Single} & \tgrp{Batch} & \tgrp{$D$} & \tgrp{$E$} & \tgrp{$L$} & \tgrp{$F$}\\
\midrule
\inputtable tables/appendix/later-learned.tex
\bottomrule
\end{tabular*}
\caption{Learned allocation, exchanges four and five. Rates are joint test accuracy in percent. Margin spends both waits on the half with the smallest first early margins. Single chooses between $E,L$ using the fitted rewards. Batch optimizes the global assignment. The last four columns count its assignments.}
\label{tab:ap-later-learned}
\end{table*}

For an offline global upper bound (\texttt{Batch}), let $V_{i,j}$ denote the
maximum predicted total across the first $i$ dialogues using exactly $j$ waits,
initialized with $V_{0,0}=0$ and $-\infty$ for infeasible entries. With fitted
scores $p_{it}$ and costs $c_t = (0, 1, 1, 2)$ in $(D, E, L, F)$ order, exact
dynamic programming computes $V_{i,j} = \max_t \{V_{i-1, j-c_t} + p_{it}\}$
and backtracks from $V_{N,N}$ (verified against exhaustive search on small
tables). Because \texttt{Batch} inspects the entire test feature batch, it
provides no online guarantee; on slot-aware CrossWOZ Ridge~4B, it concentrates
almost all waits (213~$D$, 213~$F$, 29 single waits) to reach 22.86\% versus
9.67\% for \texttt{Single}, whereas on coarse domain--intent pairs both tie at
63.96\%.

\paragraph{Post-hoc re-scoring diagnostics.}
Each reader's paired early/timely hit indicators take four binary states per
turn. Letting $P$ be the normalized $4\times 4$ joint frequency table across
the two turns and $M_{ij}$ the odd-adjusted $\text{Split} - O^+$ cell payoff,
the observed and cross-dialogue independent-pairing gaps are
$\sum_{ij} P_{ij} M_{ij}$ and $\sum_{ij} P_{i\cdot} P_{\cdot j} M_{ij}$,
respectively (equivalently averaging over all permutations of second turns
without generating new text, with both marginals recomputed per dialogue
bootstrap). Under partial credit $r \in [0, 1/2]$ for a single correct turn,
holding the odd-dialogue assignment fixed preserves schedule monotonicity, so
both Split and $O^+$ are affine in $r$; whenever $G(0) > 0$, the zero-crossing
credit is $r^* = G(0)/(2[G(0) - G(1/2)])$ (Table~\ref{tab:repairing}).
Slot-removal re-scoring strips slot names from both predicted and reference
sets and merges duplicates while keeping predictions fixed (distinct from
training a new coarse head). Training coverage of both test slot-aware labels
at their respective turns is 550/873 (MultiWOZ), 440/455 (CrossWOZ), and
543/600 (RiSAWOZ).

\begin{table*}[tbp]
\centering\small
\setlength{\tabcolsep}{1.2pt}
\begin{tabular*}{\textwidth}{@{\extracolsep{\fill}}llrrrrrrrrr@{}}
\toprule
\tgrp{Data} & \tgrp{Fit} & \tgrp{Indep.} & \tgrp{Extra} & \tgrp{95\% interval} & \tgrp{Drop} & \tgrp{Change} & \tgrp{95\% interval} & \tgrp{$G(.25)$} & \tgrp{95\% interval} & \tgrp{$r^*$}\\
\midrule
\inputtable tables/appendix/robustness-pairs.tex
\bottomrule
\end{tabular*}
\caption{Post hoc comparisons at turns four and five (points). Indep.\ pairs positions independently.
Extra is the observed gap minus Indep. Drop removes slot names while keeping predictions fixed. Change is the
observed gap minus Drop. $G(.25)$ gives quarter credit for one correct slot-aware action. $r^*$ is the
break-even credit for a positive original gap. All intervals are pointwise.}
\label{tab:repairing}
\end{table*}

\paragraph{Expanded forecast menus and current-only controls.}
To test whether allocation gains rely on cross-turn history integration or a
single weak reader, we enlarge the rival's forecast menu. First, allowing a
latest-message-only head (indicators $r, s$) whenever a wait is spent yields
the enlarged ceiling $((a \lor x \lor r)b) \lor (a(b \lor y \lor s))$, which
raises CrossWOZ Ridge~4B's $O^+$ hits only slightly (65 to 67; Split gap
5.91~pp), while current-only heads with two waits already solve 173 dialogues
for 4B (and 147 vs.\ 142 full-prefix hits for 2B), leaving just 4 of 125
double corrections solved exclusively by two full timely prefixes.
Table~\ref{tab:menu} further compares fixed Ridge~4B Split against hindsight
rivals allowed to select either ridge reader per dialogue (\texttt{Either}),
switch readers per decision (\texttt{Switch}), or also invoke either
latest-message head (\texttt{Latest}), as well as granting Split the same
per-decision menu (\texttt{Both}, \texttt{Both + latest}).

\begin{table}[tbp]
\centering\small
\setlength{\tabcolsep}{1pt}
\begin{tabular*}{\linewidth}{@{\extracolsep{\fill}}lrrrr@{}}
\toprule
\tgrp{Menu} & \tgrp{Hits} & \tgrp{Split} & \tgrp{Gap} & \tgrp{95\% interval}\\
\midrule
\inputtable tables/appendix/robustness-menu.tex
\bottomrule
\end{tabular*}
\caption{CrossWOZ. Hits counts dialogues solved by the expanded $O^+$.
Split is a percentage and Gap subtracts the hit rate in points.}
\label{tab:menu}
\end{table}

\section{Interactive service simulations}
\label{app:closed}

This appendix details the ConvLab-2 CrossWOZ environment, the MLP reference
policies (Fits~A and~B), equal-proposal controls ($K$), and baseline
patient-user diagnostics underlying \S\ref{sec:sim}; the causal user-patience
sweep and closed-loop Qwen3-4B policies appear in Appendix~\ref{app:v2}.

\paragraph{State representation, MLP actors, and simulator execution.}
Using the pinned CrossWOZ act-level interface, we reconstruct RuleDST states in
original dialogue order: early vectors contain the previous user act, previous
system act, and prior database state (empty initially), whereas timely vectors
add the current user act update (328 state features, 155 system act entries
including domain and repetition markers; 2 test template occurrences fall
outside this vocabulary). On 42,346 training and 4,229 validation turns, we
train separate early and timely two-layer 100-unit ReLU MLPs (58,655
parameters) with unweighted multilabel soft-margin loss, Adam
($\text{lr}=0.001$, batch size 32, 26,480 updates over 20 epochs), keeping the
earliest minimum-validation-loss checkpoint and matching initial weights and
batch order within each fit (seeds 20261218112 and 20261218113 for Fits~A
and~B). Under the native threshold ($p > 0.5$), early heads frequently emit
empty proposals (Table~\ref{tab:ap-closed-model}).

\begin{table*}[tbp]
\centering\small
\setlength{\tabcolsep}{3pt}
\begin{tabular*}{\textwidth}{@{\extracolsep{\fill}}llrrrrrrrr@{}}
\toprule
\tgrp{Fit} & \tgrp{Actor} & \tgrp{Epoch} & \tgrp{Proposed} & \tgrp{Correct} & \tgrp{Empty} & \tgrp{Precision} & \tgrp{Recall} & \tgrp{F1} & \tgrp{Exact}\\
\midrule
\inputtable tables/appendix/closed-model.tex
\bottomrule
\end{tabular*}
\caption{Predicting the released action vectors at all 4,238 human test decisions. Proposed and correct are counts of active vector entries and true positives. Empty counts decisions with no active prediction. Precision, recall and F1 use micro counts. The last four columns are percentages.}
\label{tab:ap-closed-model}
\end{table*}

For closed-loop evaluation, each of the 500 test goals is rolled out across 8
paired seeds ($20261218112 + 8i + j$, yielding 4,000 rollouts per regime;
goal-clustered bootstrap CIs condition on each fit). Every rollout initializes
a fresh user, resets mutable database range constraints before each query, and
samples the current user act \emph{after} fixing any early proposal.
Termination is checked on the user turn before the system acts; outside target
turns~4--5, all policies use the timely threshold actor. Active entries are
realized by the released lexicalizer, with a safeguard that suppresses an
incomplete taxi entry if the database returns a missing route (never triggered
under threshold at turns~4--5, and affecting at most 7 target-turn steps under
$K \in \{2,3\}$). Because schedules can consume different random draws after
diverging, identical seeds induce pairing without forcing identical later user
turns.

\paragraph{Endpoints, proposal-count control ($K$), and wait accounting.}
Whereas Table~\ref{tab:ap-closed-imitation} scores offline vector agreement on
recorded dialogues, closed-loop evaluation measures symbolic goal completion by
turn~15 (Table~\ref{tab:ap-closed-primary}). To remove the empty-proposal
confound of the native threshold, we also enforce top-$K$ proposals
($K \in \{1,2,3\}$, tie-broken by vocabulary order) across all schedules at
reached target turns (outside turns~4--5, the native threshold remains fixed;
note that lexicalization can still suppress or drop entries, so $K$ equalizes
proposed rather than delivered acts). Within the turns~4--5 window, local wait
allowances are 1 in expectation for Split, 1 for a fixed single wait $V$,
$\le 1$ for Gate, and 2 for $F$; a wait counts only if the turn is reached
before user termination. Table~\ref{tab:use} reports realized waits inside and
outside the window alongside mean user turns, and Table~\ref{tab:contrasts}
summarizes the matched-window finish contrasts.

\begin{table*}[tbp]
\centering\small
\setlength{\tabcolsep}{3pt}
\begin{tabular*}{\textwidth}{@{\extracolsep{\fill}}llrrrrrrr@{}}
\toprule
\tgrp{Fit} & \tgrp{Turns} & \tgrp{Eligible} & \tgrp{$F$} & \tgrp{$D$} & \tgrp{$E$} & \tgrp{$L$} & \tgrp{$O^+$} & \tgrp{Split gap}\\
\midrule
\inputtable tables/appendix/closed-imitation.tex
\bottomrule
\end{tabular*}
\caption{Joint vector agreement on recorded dialogues under the threshold actors. Last column gives $100$ times the mean of $(F+D)/2-O^+$. For this diagnostic we use the expected allowance even for odd sample sizes.}
\label{tab:ap-closed-imitation}
\end{table*}

\begin{table*}[tbp]
\centering\small
\setlength{\tabcolsep}{3pt}
\begin{tabular*}{\textwidth}{@{\extracolsep{\fill}}llrrrrrrrr@{}}
\toprule
\tgrp{Fit} & \tgrp{Turns} & \tgrp{$F$} & \tgrp{$D$} & \tgrp{$E$} & \tgrp{$L$} & \tgrp{Split} & \tgrp{$O^+$} & \tgrp{Gap} & \tgrp{95\% interval}\\
\midrule
\inputtable tables/appendix/closed-primary.tex
\bottomrule
\end{tabular*}
\caption{Simulated finish by the fifteenth user turn under the threshold actors (\%). Compare the split to hindsight within each of 4,000 paired rollouts. The primary row is A, turns four and five. The same all-timely run serves both windows.}
\label{tab:ap-closed-primary}
\end{table*}

\paragraph{Learned gates and sensitivity bounds.}
We fit validation gates on 500 validation goals $\times$ 8 seeds (starting at
$20261218114 + 100000$) using pre-reply states captured before sampling the
current user act (zero-padded with a missing indicator if the dialogue ended
earlier, excluding goal, seed, future acts, or outcomes). Validation and test
sets share no initial goals; omitting the single test goal appearing in
training leaves the $K=2$ staged-ridge gaps unchanged at 1.578 and 1.879~pp.
For each fit and $K$, we fit linear ridge regression ($\lambda=10$, unscaled
binary features, unpenalized intercept): stage~2 predicts $(L, D)$ returns from
concatenated states using 5-fold goal-grouped validation cross-validation to
form held-out continuation targets for stage~1 ($E$ vs.\ deferral), then refits
stage~2 on all validation goals (breaking ties toward $E$ over deferral and $L$
over $D$). Table~\ref{tab:ap-closed-learned} compares this two-stage Gate
(\texttt{R2}) against single-stage and fixed baselines as well as 128
extremely randomized trees (min leaf size 32, seed
$20261218114 \bmod 2^{32}$).

\begin{table*}[tbp]
\centering\small
\setlength{\tabcolsep}{1.65pt}
\begin{tabular*}{\textwidth}{@{\extracolsep{\fill}}llrrrrrrrrrr@{}}
\toprule
\tgrp{Fit} & \tgrp{$K$} & \tgrp{$F$} & \tgrp{Val} & \tgrp{R1} & \tgrp{R0} & \tgrp{R2} & \tgrp{T1} & \tgrp{T0} & \tgrp{T2} & \tgrp{Gap} & \tgrp{95\% interval}\\
\midrule
\inputtable tables/appendix/closed-learned.tex
\bottomrule
\end{tabular*}
\caption{Simulated finish (\%). Val picks one position globally on validation. R denotes ridge and T extremely randomized trees. Suffix 1 chooses $E,L$ from the first state, 0 also permits $D$, and 2 makes the decision in two stages. Gap is $F$ minus R2. Cut uses the score threshold.}
\label{tab:ap-closed-learned}
\end{table*}

To bound sensitivity to rollout pairing and hindsight information
(Table~\ref{tab:ap-closed-ceiling}), within any stratum of $m$ replicates with
success counts $(n_D, n_E, n_L)$, arbitrary re-pairing bounds the union
$O^+$ within $[\max(n_D, n_E, n_L), \min(m, n_D + n_E + n_L)]$ without altering
Split's mean; summing across goals or across identical incoming turn-4 prefixes
yields sharp algebraic intervals. Keeping the original pairing fixed, the
public-state staged test optimum at first state $b$ achieves
$\max\{S_E(b),\ \sum_z \max_{j \in \{D,L\}} S_j(b,z)\}$ over deferred next
states $z$ (verified against exhaustive enumeration on synthetic tables).

\begin{table*}[tbp]
\centering\small
\setlength{\tabcolsep}{1.5pt}
\begin{tabular*}{\textwidth}{@{\extracolsep{\fill}}llrrrrrrrr@{}}
\toprule
\tgrp{Fit} & \tgrp{$K$} & \tgrp{Prefixes} & \tgrp{All pairings} & \tgrp{Same prefix} & \tgrp{States} & \tgrp{Pairs} & \tgrp{First} & \tgrp{Staged} & \tgrp{$O^+$}\\
\midrule
\inputtable tables/appendix/closed-ceiling.tex
\bottomrule
\end{tabular*}
\caption{Sensitivity to pairing and to the selector's information. The two ranges are sharp finite bounds for Split minus $O^+$ in points. States counts distinct first states. Pairs counts distinct pairs along the deferred branch. First and Staged are test optima on these states (\%). Prefixes counts distinct within-goal histories through the fourth user message or termination, summed over goals.}
\label{tab:ap-closed-ceiling}
\end{table*}

\paragraph{Turn-4 request coverage and decay across deadlines.}
To trace user repair under baseline patient users, we deduplicate turn-4 user
\texttt{Request} fields by \texttt{(domain, slot)} (identical across schedules
within each paired rollout) and track subsequent \texttt{Inform}/\texttt{Recommend}
coverage by turn~4, turn~5, and turn~15, alongside finish rates at turn~6 (the
first post-window check, for which Gate is not re-optimized) and turn~15
(Tables~\ref{tab:fields} and~\ref{tab:duration}; turn-5 requests are
post-treatment and therefore not conditioned on). Under $K=2$, early misses are
overwhelmingly repaired: in Fit~A under $D$, 3,904 of 3,999 missed turn-4
requests recur at turn~5 (Fit~B coverage rises from 18.85\% to 66.86\% by
turn~15 vs.\ 67.79\% to 72.73\% under $F$), shrinking the $F - \text{Gate}$
finish gap from turn~6 to turn~15 (Table~\ref{tab:duration}). Both the
exploratory $K=1 \to 3$ sweep (Table~\ref{tab:ap-closed-modifier}) and
stratifying $K=2$ runs by turn-4 request count (0, 1, or $\ge 2$ fields:
1,022 / 1,456 / 1,522 trajectories with $F - \text{Gate}$ finish differences of
42 / 21 / 0 for Fit~A; 969 / 1,561 / 1,470 with 21 / 19 / 35 for Fit~B) show
that wait gains are not driven solely by multi-request turns, motivating the
direct causal user-patience interventions in Appendix~\ref{app:v2}.

\begin{table*}[tbp]
\centering\small
\setlength{\tabcolsep}{3pt}
\begin{tabular*}{\textwidth}{@{\extracolsep{\fill}}lrrrrrr@{}}
\toprule
\tgrp{Fit} & \tgrp{Versus $E$} & \tgrp{Interval} & \tgrp{Versus $L$} & \tgrp{Interval} & \tgrp{Versus staged ridge} & \tgrp{Interval}\\
\midrule
\inputtable tables/appendix/closed-modifier.tex
\bottomrule
\end{tabular*}
\caption{Exploratory change in the advantage of $F$ from one to three proposed acts. We resample once per goal across counts and contrasts and use percentile limits at $0.025/6$ and $1-0.025/6$. These six intervals account for the displayed comparisons only.}
\label{tab:ap-closed-modifier}
\end{table*}

\begin{table*}[tbp]
\centering\small
\setlength{\tabcolsep}{1.2pt}
\begin{tabular*}{\textwidth}{@{\extracolsep{\fill}}lllrrrrrrrr@{}}
\toprule
\tgrp{Fit} & \tgrp{$K$} & \tgrp{$V$} & \tgrp{$S{-}O^+$} & \tgrp{Interval} & \tgrp{$S{-}V$} & \tgrp{Interval} & \tgrp{$S{-}G$} & \tgrp{Interval} & \tgrp{$F{-}G$} & \tgrp{Interval}\\
\midrule
\inputtable tables/appendix/robustness-contrasts.tex
\bottomrule
\end{tabular*}
\caption{Differences in simulated finish rates in points with pointwise 95\% intervals. $S$ is Split.
$V$ picks a common position for all goals on validation. $G$ is staged ridge. $O^+$ sees each test outcome.
Only the last comparison gives the first policy two waits per dialogue.}
\label{tab:contrasts}
\end{table*}

\begin{table*}[tbp]
\centering\small
\setlength{\tabcolsep}{2pt}
\begin{tabular*}{\textwidth}{@{\extracolsep{\fill}}llrrrrrrrrrr@{}}
\toprule
\multirow{2}{*}{\tgrp{Fit}} & \multirow{2}{*}{\tgrp{$K$}} & \multicolumn{4}{c}{\tgrp{Waits inside}} & \multicolumn{4}{c}{\tgrp{Waits outside}} & \multicolumn{2}{c}{\tgrp{User turns}}\\
\cmidrule(lr){3-6}\cmidrule(lr){7-10}\cmidrule(lr){11-12}
 &  & \thd{$S$} & \thd{$V$} & \thd{$G$} & \thd{$F$} & \thd{$S$} & \thd{$V$} & \thd{$G$} & \thd{$F$} & \thd{$G$} & \thd{$F$}\\
\midrule
\inputtable tables/appendix/robustness-use.tex
\bottomrule
\end{tabular*}
\caption{Mean timely decisions per rollout inside and outside the target window. User turns include the
terminating act or the full fifteen turns at truncation. An empty proposal still counts as a decision.}
\label{tab:use}
\end{table*}

\begin{table*}[tbp]
\centering\small
\setlength{\tabcolsep}{2pt}
\begin{tabular*}{\textwidth}{@{\extracolsep{\fill}}llrrrrrr@{}}
\toprule
\tgrp{Fit} & \tgrp{Rule} & \tgrp{Requests} & \tgrp{Turn 4} & \tgrp{By turn 5} & \tgrp{End} & \tgrp{Finish by 6} & \tgrp{Finish by 15}\\
\midrule
\inputtable tables/appendix/robustness-field.tex
\bottomrule
\end{tabular*}
\caption{Two proposed acts per reached target decision. Requests and the next three columns count
fourth-turn fields requested and addressed. The last two columns measure task finish (\%).}
\label{tab:fields}
\end{table*}

\begin{table*}[tbp]
\centering\small
\setlength{\tabcolsep}{1pt}
\begin{tabular*}{\textwidth}{@{\extracolsep{\fill}}lrrrrrrrr@{}}
\toprule
\tgrp{Fit} & \tgrp{Immediate} & \tgrp{Interval} & \tgrp{Eventual} & \tgrp{Interval} & \tgrp{By turn 6} & \tgrp{Interval} & \tgrp{Reduction} & \tgrp{Interval}\\
\midrule
\inputtable tables/appendix/robustness-duration.tex
\bottomrule
\end{tabular*}
\caption{Two waits minus staged ridge with two proposed acts, in points (95\% intervals).
Immediate and Eventual refer to fourth-turn field coverage. By turn 6 is the finish gap.
Reduction subtracts the finish gap at turn fifteen from that at turn six.}
\label{tab:duration}
\end{table*}

\section{Generative LLMs, causal patience, and modern stopping details}
\label{app:v2}

This appendix documents the implementation details and full breakdowns
for our autoregressive generative LLM evaluations (\S\ref{sec:allocation}),
causal user-patience interventions and closed-loop LLM agent
(\S\ref{sec:sim}), and modern LLM reader on \textsc{GuessWhat?!}
(\S\ref{sec:games}). Throughout Appendix~\ref{app:v2} tables, cell shading
encodes sign and magnitude (green: positive; red: negative; blue: higher
turn-4 repair; amber: flip threshold $r^*$; darker $=$ larger magnitude).

\subsection{Autoregressive generative LLMs on service dialogues}

\paragraph{Backbones, LoRA training, and 2-shot protocols.}
We evaluate three open instruction-tuned backbones across two families
and three scales on the exact eligible turn~4--5 splits of
Table~\ref{tab:gen_tod} (CrossWOZ 4,505/449/455; RiSAWOZ 9,322/560/600;
MultiWOZ~2.1 6,397/892/873):
Qwen3-4B-Instruct-2507 \citep{qwen}, Qwen2.5-Coder-7B-Instruct
\citep{qwen25coder}, and IBM Granite-3.3-2B-Instruct \citep{granite}.
Target actions are serialized as sorted semicolon-separated
\texttt{domain|intent|slot} strings (or \texttt{NONE}), permitting open
action combinations absent from training.
For each corpus and backbone we train three separate LoRA adapters
($r=16$, $\alpha=32$, dropout $0.05$, all attention and MLP projections,
BF16, cosine LR $2\times10^{-4}$, 2 epochs, selecting the best epoch on
validation exact slot match): an \texttt{early} adapter on turns~4--5
pre-reply prefixes, a \texttt{timely} adapter on full timely prefixes,
and a \texttt{latest} adapter conditioned only on the current user turn.
Greedy decoding (\texttt{do\_sample=False}) extracts generated action
sets and turn-4 pre-reply token log-probability confidence features
(top-1 log-prob, first-token margin, mean/sum sequence log-prob, input
length) to fit the per-dialogue one-wait Selector (\S\ref{sec:allocation})
and the offline dynamic-programming \emph{Batch} allocator over
$\{D,E,L,F\}$ (Appendix~\ref{app:later}).
We also evaluate zero-tuning 2-shot prompting with a concise
training-split schema hint on Qwen3-4B and Qwen2.5-Coder-7B, and scale
the identical 2-shot protocol (same demonstrations, schema hints, parser,
and 20,000-draw bootstrap) to two frontier API models across all three
corpora (16,252 request keys cached in Dec.\ 2026): DeepSeek-V4-Pro
(\texttt{deepseek/deepseek-v4-pro}, \texttt{thinking=disabled},
temperature 0, \texttt{max\_tokens=128}; abbreviated DeepSeek-V4) and
GPT-6.3-Astra (\texttt{codex/gpt-6.3-astra},
\texttt{reasoning\_effort=low}, \texttt{max\_tokens=256}; abbreviated
GPT-6.3).

\paragraph{Shared-parameter reply-masking control.}
Whereas all four 2-shot models already hold a single frozen parameter
set fixed across early and timely prompts, we also rule out parameter
confounding in fine-tuned models by training a single shared-parameter
Qwen3-4B LoRA adapter jointly across both early and timely turn~4--5
views under one unified prompt template whose \emph{only} difference is
replacing the current user turn with \texttt{[MASKED]}. Across all three
corpora (bottom block of Table~\ref{tab:app_gen_tod}), this control
matches the separate-adapter results closely: CrossWOZ
+\stat{v2-shlora-cw-gap}~pp (\stat{v2-shlora-cw-ci}, Indep.\
+\stat{v2-shlora-cw-indep}, $G(0.25)=\stat{v2-shlora-cw-g25}$,
$r^*=\stat{v2-shlora-cw-rstar}$, No-Slot \stat{v2-shlora-cw-proj}),
RiSAWOZ \stat{v2-shlora-rs-gap} (\stat{v2-shlora-rs-ci}), and MultiWOZ
\stat{v2-shlora-mw-gap} (\stat{v2-shlora-mw-ci}).

\begin{figure*}[tbp]
\centering
\includegraphics[width=\textwidth]{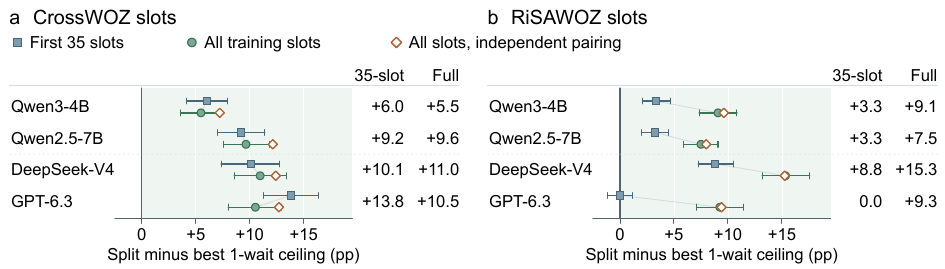}
\caption{Prompt-schema sensitivity on CrossWOZ (56 training slots) and RiSAWOZ
(99 training slots) for all four 2-shot models (95\% CIs). Listing all training
slots enlarges raw RiSAWOZ gaps relative to the compact 35-slot hint, yet
independent cross-dialogue pairing (hollow diamonds) still reproduces almost the
entire full-slot gap.}
\label{fig:app_schema}
\end{figure*}

\paragraph{Slot lists in the 2-shot prompts.}
Table~\ref{tab:gen_tod} uses prompts listing every training slot: 56 for
CrossWOZ and 99 for RiSAWOZ (MultiWOZ has 28). A compact prompt lists
only the first 35 sorted slots. Figure~\ref{fig:app_schema} and
Table~\ref{tab:app_schema} compare the two, and
Table~\ref{tab:app_compact} gives the full 35-slot and MultiWOZ rows.
Listing all slots alters raw scores most strongly on RiSAWOZ, where 491
of 600 test dialogues contain a slot outside the first 35. Under the
full slot list, all eight gaps are positive slot-exact and negative
without slot names, with independent pairing reproducing nearly all of
each; seven of the eight turn negative at $r=0.25$, while
DeepSeek-V4-Pro on RiSAWOZ stays at +\stat{fs-rs-dsv4-g25}
(\stat{fs-rs-dsv4-g25-ci}) and flips at $r^*=\stat{fs-rs-dsv4-rstar}$
(with 35 slots, one No-Slot gap was positive: Qwen3-4B on RiSAWOZ,
+2.83~pp).

\begin{table*}[tbp]
\centering\begingroup\footnotesize\arrayrulecolor{ruleline}
\setlength{\tabcolsep}{6.0pt}
\begin{tabular}{@{}l l r r c r r r r@{}}
\toprule
 \multirow{2}{*}{\tgrp{Data}} & \multirow{2}{*}{\tgrp{Model (2-shot)}} & \multicolumn{3}{c}{\tgrp{Split$-$O$^+$ gap (pp)}} & \multicolumn{4}{c}{\tgrp{Full-schema audit}}\\
\cmidrule(lr){3-5}\cmidrule(l){6-9}
 &  & \thd{35-slot} & \thd{Full} & \thd{Full 95\% CI} & \thd{Indep.} & \thd{$G(.25)$} & \thd{No-Slot} & \thd{Flip $r^*$}\\
\midrule
\inputtable tables/appendix/v2-schema-app.tex
\bottomrule
\end{tabular}
\endgroup
\caption{Compact (first 35 slots) vs.\ full slot lists in the 2-shot prompts
(CrossWOZ 56 slots, RiSAWOZ 99 slots; MultiWOZ has only 28 slots, so its prompts
are already complete). All gaps are in percentage points.}
\label{tab:app_schema}
\end{table*}

\begin{table*}[tbp]
\centering\begingroup\footnotesize\arrayrulecolor{ruleline}
\setlength{\tabcolsep}{3.0pt}
\begin{tabular}{@{}l l r r r r c r c r@{}}
\toprule
 \multirow{2}{*}{\tgrp{Data}} & \multirow{2}{*}{\tgrp{Reader}} & \multicolumn{3}{c}{\tgrp{Joint (\%)}} & \multicolumn{2}{c}{\tgrp{Split$-$O$^+$}} & \multicolumn{2}{c}{\tgrp{No-Slot}} & \multirow{2}{*}{\tgrp{$r^*$}}\\
\cmidrule(lr){3-5}\cmidrule(lr){6-7}\cmidrule(lr){8-9}
 &  & \thd{$F$} & \thd{$O^+$} & \thd{Split} & \thd{pp} & \thd{95\% CI} & \thd{pp} & \thd{95\% CI} & \\
\midrule
\inputtable tables/appendix/v4-compact-app.tex
\bottomrule
\end{tabular}
\endgroup
\caption{Equal-wait rows outside Table~\ref{tab:gen_tod}: 2-shot readers with the
compact 35-slot prompt, and all MultiWOZ~2.1 readers ($n=873$). No MultiWOZ
reader has a positive gap.}
\label{tab:app_compact}
\end{table*}

\paragraph{Deployable one-wait rivals.}
The Selector of Appendix~\ref{app:later} is fitted on validation
dialogues using the turn-4 pre-reply confidence features above and
assigns $E$ or $L$ to every test dialogue. Table~\ref{tab:app_selector}
compares Split against this Selector and against the better
\emph{fixed} single wait. For ridge readers, archived per-dialogue
predictions yield exact paired bootstrap CIs (20,000 draws). For LoRA
and 2-shot runs, only joint counts were archived (single-turn hits,
$D/E/L/F/O^+$ hits, Split wins/losses vs.\ $O^+$, and Selector accuracy
and $E/L$ shares), which fix the mean of $\text{Split}-\text{Selector}$
but not its per-dialogue variance. We therefore use a linear program to
identify the count-consistent per-dialogue table with maximum variance
and bootstrap it (20,000 draws); substituting minimum variance shifts no
LoRA endpoint by more than 0.55~pp (0.00~pp on 7 of 12 CrossWOZ/RiSAWOZ
LoRA cells) and reproduces recorded $\text{Split}-O^+$ intervals within
0.14~pp. As an exact check without LP bounds, fitting a
validation-trained pre-reply character-TF--IDF Selector directly on the
archived per-dialogue LoRA predictions (20,000 exact paired bootstrap
draws) reproduces the CrossWOZ reversal across all four LoRA readers:
from +12.71 ([9.31, 16.11], Qwen3-4B), +15.67 ([12.71, 18.64],
Qwen2.5-7B), +14.80 ([11.62, 17.87], Granite-2B), and +15.03~pp
([11.74, 18.21], Qwen3-4B shared) with slots to $-$5.93
([$-$9.00, $-$2.85]), $-$7.69 ([$-$11.09, $-$4.17]), $-$10.76
([$-$13.85, $-$7.58]), and $-$6.26~pp ([$-$9.34, $-$3.08]) without
slots.

On CrossWOZ, all trained readers reverse against the Selector; open-weight
2-shot readers (whose Selector was run only under the 35-slot prompt)
lead slot-exact without trailing significantly when slots are dropped
(and Qwen3-4B still leads on RiSAWOZ at +8.00~pp). Under partial credit,
the better fixed single wait at each $r$ overtakes Split on CrossWOZ at
$r=\stat{sel-cw-qwen4b-rfix}$ (Qwen3-4B LoRA),
\stat{sel-cw-qwen7b-rfix} (Qwen2.5-7B LoRA),
\stat{sel-cw-granite2b-rfix} (Granite-2B LoRA),
\stat{sel-cw-ridge4b-rfix} (Ridge~4B), and \stat{sel-cw-ridge2b-rfix}
(Ridge~2B). Against the Selector, ridge flips occur at $r=0.385$ and
$0.418$, while LoRA counts bound the flip to at least $0.235$, $0.284$,
and $0.241$.

\begin{table*}[tbp]
\centering\begingroup\scriptsize\arrayrulecolor{ruleline}
\setlength{\tabcolsep}{1.8pt}
\begin{tabular*}{\textwidth}{@{\extracolsep{\fill}}l r r c r c r r c r c@{}}
\toprule
 \multirow{2}{*}{\tgrp{Reader}} & \multicolumn{5}{c}{\tgrp{Slot-exact}} & \multicolumn{5}{c}{\tgrp{No-Slot}}\\
\cmidrule(lr){2-6}\cmidrule(l){7-11}
 & \thd{Sel} & \thd{$S{-}$Sel} & \thd{95\% CI} & \thd{$S{-}$Fix} & \thd{95\% CI} & \thd{Sel} & \thd{$S{-}$Sel} & \thd{95\% CI} & \thd{$S{-}$Fix} & \thd{95\% CI}\\
\midrule
\inputtable tables/appendix/v4-selector-app.tex
\bottomrule
\end{tabular*}
\endgroup
\caption{Split ($S$) vs.\ deployable one-wait rivals at turns 4--5. \emph{Sel} is
the Selector's joint accuracy (\%); \emph{Fix} is the better fixed single wait
($E$ or $L$, chosen again on each resample); \emph{shared} is the single-adapter
LoRA control and 2-shot rows use the 35-slot prompt. $S{-}$Sel intervals are exact paired
bootstraps for ridge readers and maximum-variance count-consistent intervals
otherwise. MultiWOZ 2-shot open-weight readers are omitted because $F=0$.}
\label{tab:app_selector}
\end{table*}

\paragraph{Full diagnostic battery, deduplication, and decoding latency.}
Table~\ref{tab:app_gen_tod} reports the full diagnostic battery across
separate-adapter LoRA, open-weight 2-shot, frontier 2-shot, and
shared-parameter single-LoRA regimes, and Table~\ref{tab:app_dedup}
audits exact train--test prefix and utterance deduplication across all
five backbones: cross-dialogue independent pairing (\emph{Indep.}) vs.\
within-dialogue remainder (\emph{Extra}), quarter partial credit
$G(0.25)$, offline dynamic-programming batch allocation over
$\{D,E,L,F\}$ with total budget $N$ (\emph{Batch}, as in
Appendix~\ref{app:later}; omitted for API models without token logprobs),
continuous turn-4 Act-F1,
continuous pair-product F1 gap
($\Delta\text{F1}_{\Pi} = \text{Split}-\text{O}^+$), and exact matches
on held-out slot combinations absent from training (\emph{Unseen},
turns~4+5). The 2-shot CrossWOZ/RiSAWOZ rows of
Table~\ref{tab:app_gen_tod}, the API latencies below, and the API rows
of Table~\ref{tab:app_dedup} use the 35-slot prompt.
Interactive batch-1 GPU decoding latency on CrossWOZ turn-4 timely
inputs (64 turns after 5 warmups on an RTX PRO 6000) averages
\stat{v2-lat-7b-lora-mean}~ms (\stat{v2-lat-7b-lora-p50}~ms median) for
LoRA Qwen2.5-7B, \stat{v2-lat-7b-2s-mean}~ms for 2-shot Qwen2.5-7B, and
\stat{v2-lat-4b-2s-mean}~ms for 2-shot Qwen3-4B (merged closed-loop
Qwen3-4B timely policy: \stat{v2-lat-4b-cl-p50}~ms median,
\stat{v2-lat-4b-cl-mean}~ms mean). Median API turn-4 latency across all
test dialogues is \stat{v2-fr-cw-dsv4-latp50} /
\stat{v2-fr-rs-dsv4-latp50} / \stat{v2-fr-mw-dsv4-latp50}~ms for
DeepSeek-V4-Pro and \stat{v2-fr-cw-gpt63-latp50} /
\stat{v2-fr-rs-gpt63-latp50} / \stat{v2-fr-mw-gpt63-latp50}~ms for
GPT-6.3-Astra (CrossWOZ / RiSAWOZ / MultiWOZ).

\begin{table*}[tbp]
\centering\begingroup\footnotesize\arrayrulecolor{ruleline}
\setlength{\tabcolsep}{4.0pt}
\begin{tabularx}{\textwidth}{@{}l >{\raggedright\arraybackslash}X r r r r r r r r@{}}
\toprule
\theader\tgrp{Data} & \tgrp{Model (regime)} & \tgrp{Gap} & \tgrp{Indep.} & \tgrp{Extra} & \tgrp{$G(.25)$} & \tgrp{Batch} & \tgrp{F1$_4$} & \tgrp{$\Delta$F1$_\Pi$} & \tgrp{Unseen}\\
\midrule
\inputtable tables/appendix/v2-gen-appendix.tex
\bottomrule
\end{tabularx}
\endgroup
\caption{Full generative LLM diagnostics at turns four and five across
separate-adapter LoRA, open-weight 2-shot, frontier 2-shot, and
shared-parameter single-LoRA (reply-masking only) controls. Gap, Indep., Extra,
$G(0.25)$, and $\Delta$F1$_\Pi$ are in percentage points; Batch (offline DP
allocation over $\{D,E,L,F\}$ with total budget $N$, as in
Table~\ref{tab:ap-later-learned}, and thus not bounded by per-dialogue $O^+$)
and F1$_4$ are in percent; Unseen counts exact slot-set matches on test labels
absent from training across turns four and five.}
\label{tab:app_gen_tod}
\end{table*}

\begin{table*}[tbp]
\centering\begingroup\footnotesize\arrayrulecolor{ruleline}
\setlength{\tabcolsep}{5.2pt}
\begin{tabular}{@{}l l r r r c r r@{}}
\toprule
 \multirow{2}{*}{\tgrp{Data}} & \multirow{2}{*}{\tgrp{Model (regime)}} & \multicolumn{3}{c}{\tgrp{Split$-$O$^+$ gap (pp)}} & \multicolumn{3}{c}{\tgrp{Ultra-strict dedup audit}}\\
\cmidrule(lr){3-5}\cmidrule(l){6-8}
 &  & \thd{Full} & \thd{No-Pair} & \thd{No-Utt} & \thd{95\% CI} & \thd{Indep.} & \thd{No-Slot}\\
\midrule
\inputtable tables/appendix/v2-dedup-app.tex
\bottomrule
\end{tabular}
\endgroup
\caption{Train--test text deduplication audit across all five LLMs and three
corpora. \emph{No-Pair} drops any test dialogue whose 6/9-turn prefix or turn
4--5 user utterance pair appears in training (CrossWOZ 0/455 dropped, $n=455$;
RiSAWOZ 21/600 dropped, $n=579$; MultiWOZ 15/873 dropped, $n=858$).
\emph{No-Utt} additionally drops any test dialogue where \emph{either} the
turn-4 or turn-5 user utterance appears individually in training turns 4--5
(CrossWOZ $n=367$, RiSAWOZ $n=354$, MultiWOZ $n=790$). All five CrossWOZ gaps
stay positive under \emph{No-Utt}, with independent pairing at least as large, and
every No-Slot gap stays negative. Three small gaps move to or from zero:
RiSAWOZ Qwen3-4B ($-0.75\to0.00$) and GPT-6.3 ($0.00\to0.42$), and MultiWOZ
Qwen2.5-7B ($-0.23\to0.00$). API rows use the 35-slot prompt.}
\label{tab:app_dedup}
\end{table*}

\subsection{Full causal user-patience sweep and LLM-to-LLM diagnostic}
To isolate why baseline $F-\mathrm{Gate}$ decays from turn~6 to turn~15
in ConvLab-2 CrossWOZ, we subclass \texttt{Simulator} without altering
ConvLab-2's symbolic goal-completion criterion (\texttt{is\_terminated}).
The subgoal-routed simulator directs each system answer to the active
subgoal that generated the request while keeping abandoned slots inside
the full-goal verifier, so changing re-ask behavior never relaxes the
completion criterion; before any intervention, the baseline regime
reproduces the archived validation and test rollout arrays bit-for-bit
across all 4,000 validation and 4,000 test rollouts.
We sweep nine user regimes across both MLP fits (A and B) and both
action budgets ($K=2$ and native threshold Cut), plus closed-loop
Qwen3-4B policies, evaluating 500 test goals $\times$ 8 paired seeds
(4,000 rollouts/regime) and refitting the two-stage ridge Gate cleanly
on validation goals per regime and per metric (finish and continuous
slot fulfillment; Table~\ref{tab:app_patience}).
The interventions span slot-level re-ask caps $R\in\{\infty,2,1,0\}$,
dialogue-level frustration hang-ups $P\in\{4,3,2\}$ (unsuccessful
termination after $P$ turns with an unanswered \texttt{Request}), and
surgical turn~4--5 repeat probabilities $p_{\text{win}}\in\{0.5,0.0\}$
(leaving turns~1--3 unchanged).

\paragraph{Gate assignments and Split vs.\ Gate.}
Table~\ref{tab:app_gate} reports Gate's $D/E/L$ assignment shares and
within-group finish rates: for Qwen3-4B, Gate assigns one wait to
79.7--94.9\% of dialogues (mostly turn~4), with finish rates differing
across assigned groups (e.g., 54.5/57.6/55.8\% under patient users and
15.3/33.5/17.2\% at $R=0$; MLPs under patient users similarly vary at
\stat{gate-a-D-fin}/\stat{gate-a-E-fin}/\stat{gate-a-L-fin}\% on Fit~A
and \stat{gate-b-D-fin}/\stat{gate-b-E-fin}/\stat{gate-b-L-fin}\% on
Fit~B, whereas non-baseline MLP regimes archived assignment counts
only). Across all 18 MLP regimes (Table~\ref{tab:app_split}),
$\text{Split}-\text{Gate}$ finishes significantly fewer goals in
\stat{spg-k2-worse} regimes at $K=2$ and more in only
\stat{spg-k2-better} (Fit~B, $p_{\text{win}}=0$); under native
thresholding it trails significantly in \stat{spg-cut-worse} and leads
significantly in \stat{spg-cut-better} (all at $R=0$ or suppressed windows). On
continuous slot fulfillment (with Gate fitted to slots per regime),
Split is significantly worse in \stat{spg-k2-slot-worse} ($K=2$) and
\stat{spg-cut-slot-worse} (Cut) of 18 regimes and never better.

\begin{table*}[tbp]
\centering\begingroup\footnotesize\arrayrulecolor{ruleline}
\setlength{\tabcolsep}{4.2pt}
\begin{tabular}{@{}l l r r r r r r r r r r r r@{}}
\toprule
 \multirow{2}{*}{\tgrp{Policy}} & \multirow{2}{*}{\tgrp{User regime}} & \multicolumn{4}{c}{\tgrp{Gate assigns (\%)}} & \multicolumn{3}{c}{\tgrp{Finish in group}} & \multicolumn{5}{c}{\tgrp{Finish of each schedule (\%)}}\\
\cmidrule(lr){3-6}\cmidrule(lr){7-9}\cmidrule(l){10-14}
 &  & \thd{$D$} & \thd{$E$} & \thd{$L$} & \thd{1 wait} & \thd{$D$} & \thd{$E$} & \thd{$L$} & \thd{Gate} & \thd{$D$} & \thd{$E$} & \thd{$L$} & \thd{$F$}\\
\midrule
\inputtable tables/appendix/v4-gate-app.tex
\bottomrule
\end{tabular}
\endgroup
\caption{Gate assignment shares and task finish (500 test goals $\times$ 8
paired seeds = 4,000 rollouts/regime for Qwen3-4B and for each MLP fit at
$K=2$). \emph{Finish in group} is the finish rate of the dialogues that Gate
assigned to each schedule; -- marks non-baseline MLP regimes where only
assignment counts were recorded.}
\label{tab:app_gate}
\end{table*}

\begin{table*}[tbp]
\centering\begingroup\footnotesize\arrayrulecolor{ruleline}
\setlength{\tabcolsep}{1.6pt}
\begin{tabular*}{\textwidth}{@{\extracolsep{\fill}}l l r c r c r c r c@{}}
\toprule
 \multirow{2}{*}{\tgrp{Fit}} & \multirow{2}{*}{\tgrp{User regime}} & \multicolumn{4}{c}{\tgrp{$K=2$}} & \multicolumn{4}{c}{\tgrp{Native threshold (Cut)}}\\
\cmidrule(lr){3-6}\cmidrule(l){7-10}
 &  & \thd{Finish} & \thd{95\% CI} & \thd{Slots} & \thd{95\% CI} & \thd{Finish} & \thd{95\% CI} & \thd{Slots} & \thd{95\% CI}\\
\midrule
\inputtable tables/appendix/v4-split-app.tex
\bottomrule
\end{tabular*}
\endgroup
\caption{Split$-$Gate in points on task finish and on average goal slots filled
for the 18 MLP regimes (500 test goals $\times$ 8 seeds, goal-clustered CIs).}
\label{tab:app_split}
\end{table*}

\begin{table*}[tbp]
\centering\begingroup\footnotesize\arrayrulecolor{ruleline}
\setlength{\tabcolsep}{3.0pt}
\begin{tabularx}{\textwidth}{@{}l >{\raggedright\arraybackslash}X r r r r r r r r r@{}}
\toprule
\theader\tgrp{Fit} & \tgrp{User regime} & \tgrp{$F$} & \tgrp{Gate} & \tgrp{$F{-}G$} & \tgrp{95\% CI} & \tgrp{$S{-}G$} & \tgrp{$\Delta$Slot} & \tgrp{$D_{\text{rep}}$} & \tgrp{$D_{\text{T15}}$} & \tgrp{Cut $F{-}G$}\\
\midrule
\inputtable tables/appendix/v2-patience-app.tex
\bottomrule
\end{tabularx}
\endgroup
\caption{Complete 24-regime causal user-patience sweep on CrossWOZ: 18 MLP
regimes (Fits~A and B) plus 6 closed-loop Qwen3-4B regimes, all evaluated over
500 test goals $\times$ 8 paired seeds = 4,000 rollouts/regime. Columns $F$
through $D_{\text{T15}}$ use $K=2$ for MLPs and free decoding for Qwen3-4B;
$\Delta$Slot is continuous goal-slot fulfillment gain ($F-\mathrm{Gate}$,
points); $D_{\text{rep}}$ is the fraction of missed turn-4 requests repeated at
turn 5; $D_{\text{T15}}$ is turn-4 eventual coverage by turn 15; Cut $F{-}G$
shows the native threshold MLP policy (not applicable to Qwen3-4B). Mean
realized window waits under Split vs.\ Gate are 0.858 vs.\ 0.715 (Fit~A
baseline), 0.824 vs.\ 0.830 (Fit~A $R=0$), 0.860 vs.\ 0.700 (Qwen3-4B baseline),
and 0.832 vs.\ 0.829 (Qwen3-4B $R=0$).}
\label{tab:app_patience}
\end{table*}

\begin{figure*}[tbp]
\centering
\includegraphics[width=\textwidth]{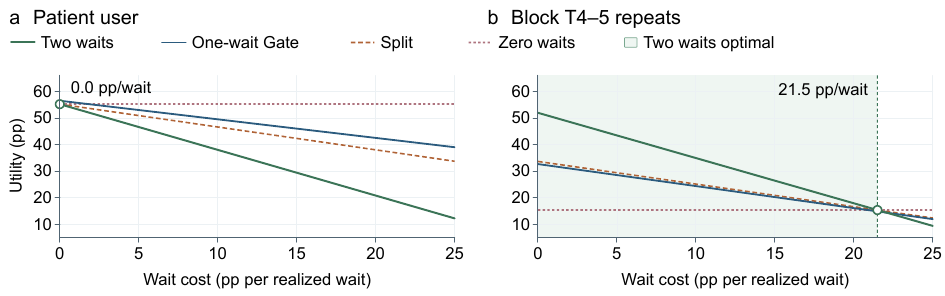}
\caption{Latency-weighted utility $U(\lambda)=\text{Success}-\lambda\cdot\text{RealizedWaits}$
for closed-loop Qwen3-4B under (a) default patient users ($R=\infty$) vs.\
(b) suppressed turn 4--5 repeats ($p_{\text{win}}=0$). Shading marks where two
waits ($F$) strictly maximizes utility over $\{D,\mathrm{Gate},\mathrm{Split},F\}$:
$0.00$ pp/wait when users repair misses ($F<\mathrm{Gate}$ even at $\lambda=0$,
with extrapolated $F{-}\mathrm{Gate}$ break-even $-1.28$ pp/wait), expanding to $21.50$ pp/wait
when repeats stop ($F>\mathrm{Gate}$ up to $22.07$ pp/wait).}
\label{fig:app_utility}
\end{figure*}

\begin{table*}[tbp]
\centering\begingroup\footnotesize\arrayrulecolor{ruleline}
\setlength{\tabcolsep}{4.8pt}
\begin{tabular}{@{}l l r r r r r r r r r@{}}
\toprule
 \multirow{2}{*}{\tgrp{Policy}} & \multirow{2}{*}{\tgrp{Regime}} & \multicolumn{4}{c}{\tgrp{Task finish (\%)}} & \multicolumn{1}{c}{\tgrp{Gap}} & \multicolumn{2}{c}{\tgrp{Realized W}} & \multicolumn{2}{c}{\tgrp{Break-even $\lambda^*$}}\\
\cmidrule(lr){3-6}\cmidrule(lr){7-7}\cmidrule(lr){8-9}\cmidrule(l){10-11}
 &  & \thd{$D$} & \thd{Gate} & \thd{Split} & \thd{$F$} & \thd{$F{-}D$} & \thd{$w_{\text{Gate}}$} & \thd{$w_{\text{Split}}$} & \thd{$F{>}G$} & \thd{$F$ best}\\
\midrule
\inputtable tables/appendix/v2-welfare-app.tex
\bottomrule
\end{tabular}
\endgroup
\caption{Outcome gap between waited and unwaited dialogues, realized window waits, and
latency-cost break-even thresholds (pp of task finish per realized wait) in
closed-loop CrossWOZ. Under Split, half of dialogues experience $D$ while half
receive $F$, so $F{-}D$ is the gap between the two groups (rose shading).
$F{>}G$ is $(F-\mathrm{Gate})/(w_F-w_{\text{Gate}})$, which for Qwen3-4B under
patient users has a 95\% interval of \stat{cl-qwen-pat-be-ci} when the realized
wait gap is held fixed; $F$ best is
$\max\{0,\min\{(F-\mathrm{Gate})/(w_F-w_{\text{Gate}}),(F-D)/w_F\}\}$, the upper-envelope
threshold below which two waits strictly beats $\{D,\mathrm{Gate},\mathrm{Split}\}$
(green shading; Figure~\ref{fig:app_utility}).}
\label{tab:app_welfare}
\end{table*}

\paragraph{Closed-loop Qwen3-4B policy and LLM user diagnostic.}
For the closed-loop generative policy, we train separate \texttt{early}
and \texttt{timely} LoRA adapters ($r=16$, 1 epoch, 42,346 training
turns) on Qwen3-4B-Instruct conditioned on structured turn history,
active domain, belief state, and KB match count, merge each adapter into
BF16 weights, and connect outputs directly to ConvLab-2's database
lexicalizer over 500 test goals $\times$ 8 paired seeds (4,000
rollouts/regime; validation Gate fitted on 250 validation goals $\times$
8 seeds = 2,000 rollouts).
In a zero-shot LLM-to-LLM diagnostic on 150 test goals pairing our
merged Qwen3-4B policy with a JSON-prompted Qwen2.5-Coder-7B-Instruct
user simulator given the remaining symbolic goal under patient vs.\
impatient instructions, the impatient LLM user eliminates turn-5
repetition of missed turn-4 requests (\stat{v2-t2-pat-drep}\% $\to$
\stat{v2-t2-imp-drep}\%) and drops eventual turn-4 coverage under $D$
from \stat{v2-t2-pat-dev15}\% to \stat{v2-t2-imp-dev15}\%. However,
without CrossWOZ-specific fine-tuning, zero-shot user prompting rarely
navigates ConvLab-2's strict \texttt{NoOffer} constraint-relaxation and
cross-domain reference rules (0.7\% full symbolic completion,
29.1--29.3\% slot completion), so controlled interventions on the
CrossWOZ simulator remain our cleanest closed-loop test.

\paragraph{Shared-parameter closed-loop control and cross-adapter diagnostics.}
To eliminate any parameter, training-convergence, or prompt-format
confound between separate \texttt{early} and \texttt{timely} adapters in
\S\ref{sec:sim}, we train a \emph{single} Qwen3-4B-Instruct LoRA
($r=16$, $\alpha=32$, 1 epoch, global batch 32) jointly on all 42,346
CrossWOZ turns $\times$ 2 views (84,692 examples) under one unified
prompt template whose \emph{only} difference is replacing the current
user message with \texttt{[MASKED]} in the early view.
After merging into BF16, we evaluate this identical weight vector across
all six user-patience regimes (alongside all six regimes for the original
separate adapters) over 500
test goals $\times$ 8 paired seeds (4,000 rollouts/regime) in the
subgoal-routed simulator (Table~\ref{tab:app_shared_closed}). The shared
policy reproduces the full dose--response (\stat{sh-pat-fg}~pp patient
$\to$ \stat{sh-w0-fg}~pp at $p_{\text{win}}=0$), the small
slot-fulfillment gain ($\Delta\mathrm{Slot}=\stat{sh-pat-slot}$ to
+\stat{sh-w0-slot}~pp), and the \stat{sh-r0-fd}--\stat{sh-w0-fd}~pp gap
between waited and unwaited dialogues (rising from
$F{-}D=\stat{sh-pat-fd}$~pp under patient users, where
$D=\stat{sh-pat-D}\%$ slightly exceeds $F=\stat{sh-pat-F}\%$ and both
trail Gate $=\stat{sh-pat-Gate}\%$). Early commitments produce 0.0\%
empty actions in closed-loop rollouts across all six shared regimes (mean 2.53--2.68 acts/turn
vs.\ 1.64--2.06 for timely), ruling out empty-action collapse as a
driver of $F-\mathrm{Gate}$. Table~\ref{tab:app_cross_diag} reports
recorded test accuracy, empty-action rates, template validity, same-turn
early/timely agreement, and cross-prompt evaluations for the original
separate adapters.

\begin{table*}[tbp]
\centering\begingroup\footnotesize\arrayrulecolor{ruleline}
\setlength{\tabcolsep}{2.2pt}
\begin{tabular*}{\textwidth}{@{\extracolsep{\fill}}l l r r r c r r r r r@{}}
\toprule
\multirow{2}{*}{\tgrp{Policy}} & \multirow{2}{*}{\tgrp{User regime}} & \multicolumn{2}{c}{\tgrp{Finish (\%)}} & \multicolumn{2}{c}{\tgrp{$F{-}\mathrm{Gate}$, finish}} & \multicolumn{1}{c}{\tgrp{$F{-}\mathrm{Gate}$}} & \multicolumn{2}{c}{\tgrp{Split$-$Gate}} & \multicolumn{1}{c}{\tgrp{Gap}} & \multicolumn{1}{c}{\tgrp{Repair}}\\
\cmidrule(lr){3-4}\cmidrule(lr){5-6}\cmidrule(lr){7-7}\cmidrule(lr){8-9}\cmidrule(lr){10-10}\cmidrule(l){11-11}
 & & \thd{$F$} & \thd{Gate} & \thd{pp} & \thd{95\% CI} & \thd{$\Delta$Slot} & \thd{Finish} & \thd{Slots} & \thd{$F{-}D$} & \thd{T4 T15}\\
\midrule
\inputtable tables/appendix/v5-shared-closed-app.tex
\bottomrule
\end{tabular*}
\endgroup
\caption{Shared-parameter single-LoRA closed-loop Qwen3-4B control across all
six user-patience regimes (top) and all six regimes for the
original separate-adapter Qwen3-4B policy (bottom; 500 CrossWOZ test goals
$\times$ 8 paired seeds = 4,000 rollouts/regime, subgoal-routed ConvLab-2 simulator, goal-clustered 95\% CIs). Under the shared policy, early
and timely decisions use the exact same weights and unified prompt, differing
only by masking the current reply. Across both policies, Split$-$Gate is
significantly negative at Patient, $R=1$, and $P=2$, significantly positive on
finish only at $p_{\text{win}}=0.5$, with 95\% CIs including zero once
repeats stop ($R=0$, $p_{\text{win}}=0$). On slots, Split$-$Gate is negative in
all 12 Qwen3-4B regimes (significantly negative in 10/12). Shading matches
Table~\ref{tab:patience}.}
\label{tab:app_shared_closed}
\end{table*}

\begin{table*}[tbp]
\centering\begingroup\footnotesize\arrayrulecolor{ruleline}
\setlength{\tabcolsep}{4.0pt}
\begin{tabular*}{\textwidth}{@{\extracolsep{\fill}}l l r r r r r c c@{}}
\toprule
\multirow{2}{*}{\tgrp{Model}} & \multirow{2}{*}{\tgrp{Prompt condition}} & \multicolumn{5}{c}{\tgrp{Recorded test turns ($n=4{,}238$)}} & \multicolumn{2}{c}{\tgrp{Early vs.\ timely agree (\%)}}\\
\cmidrule(lr){3-7}\cmidrule(l){8-9}
 & & \thd{F1} & \thd{Exact} & \thd{Acts} & \thd{Empty (\%)} & \thd{Valid (\%)} & \thd{Exact} & \thd{Jaccard}\\
\midrule
\inputtable tables/appendix/v5-cross-diag-app.tex
\bottomrule
\end{tabular*}
\endgroup
\caption{Recorded CrossWOZ test diagnostics (4,238 turns) for the
shared-parameter single-LoRA Qwen3-4B policy and native/cross-prompt
evaluations of the original separate \texttt{early}/\texttt{timely} LoRA
adapters. \emph{Acts}: mean predicted system acts per turn; \emph{Empty}:
share of turns outputting \texttt{NONE}; \emph{Valid}: share of emitted
templates matching the canonical CrossWOZ inventory. Cross-evaluating the
separate \texttt{timely} adapter on the \texttt{early} prompt template drops F1
to 3.52\% (12.06\% empty), showing why separate prompt formats cannot be
swapped directly and motivating the unified shared-parameter control in
Table~\ref{tab:app_shared_closed}.}
\label{tab:app_cross_diag}
\end{table*}

\subsection{Modern LLM reader on \textsc{GuessWhat?!}}
Alongside the 192-d GRU reference in \S\ref{sec:games}, we evaluate a
LoRA-tuned Qwen3-4B-Instruct-2507 backbone ($r=16$, 33.98M trainable
parameters including the 256-d object-grounding head, 3 epochs, batch
size 64, cosine LR $2\times10^{-4}$ for LoRA and $1.5\times10^{-3}$ for
the object head) on the identical standard (82,897/17,729/17,743) and
strict picture-disjoint (44,529/13,005/17,743) splits.
Because Qwen3-4B is strictly causal, reading hidden states at the end
tokens of turns~1, 2, and~3 in a single forward pass enforces zero
future leakage during training, while validation and test inference
explicitly scores all three counterfactual answer branches
(\texttt{Yes}, \texttt{No}, \texttt{N/A}) at each turn before feeding
into the unmodified stopping, matched-length frontier, and wait-pruning
evaluation pipeline (Appendix~\ref{app:games}).
On the picture-disjoint split, Qwen3-4B reaches
\stat{v2-gw-llmd-t1}\% / \stat{v2-gw-llmd-t2}\% /
\stat{v2-gw-llmd-t3}\% accuracy across turns~1--3, achieves
\stat{v2-gw-llmd-ret}\% One+ retention at matched length
(\stat{v2-gw-llmd-len} questions; gap \stat{v2-gw-llmd-gap}~pp,
\stat{v2-gw-llmd-gap-ci}), and removes \stat{v2-gw-llmd-rem}\% of waits
(\stat{v2-gw-llmd-w0} $\to$ \stat{v2-gw-llmd-w1}) with zero decision
changes.

\section{When the reply selects a question}
\label{app:signal}

Logged dialogues cannot reveal how a user would have answered a different
follow-up question. To isolate that decision, consider a known binary
attribute table whose $n$ rows are candidate targets (drawn uniformly) and
whose columns are binary questions. A planner asks up to three questions, and
a decoder observes the chosen questions and all true answers before guessing
one row; questions in a batch must be chosen together. Under a single wait,
the planner may ask $(1,2)$ or $(2,1)$ questions with clean feedback,
achieving optimal expected hits (accuracy multiplied by $n$) denoted by $B$;
under clean replies, each nonempty transcript contributes one hit. With two
waits, the first answer arrives cleanly, whereas before choosing the third
question the planner sees only a noisy message $z$ about the second bit drawn
from a known channel $K(z\mid i)$ independent of the target given that bit,
with total-variation quality
$\tau=\tfrac12\sum_z|K(z\mid 1)-K(z\mid 0)|$. The planner may always fall back
to the one-wait policy.

\begin{theorem}
\label{thm:four}
For any such table and channel, the optimal gain in hits from allowing a
second wait takes one of four forms:
\[
 0,\qquad \tau,\qquad 2\tau,\qquad (2\tau-1)_+.
\]
All four occur. The threshold form $(2\tau-1)_+$ requires at least eight rows
and four questions in the menu, and these sizes suffice.
\end{theorem}

\begin{proof}
Fix the first question $q$. On each answer branch $x\in\{0,1\}$ two questions
remain; let $F_x$ and $W_x$ be the optimal clean hits when choosing those two
questions together versus sequentially. Because any three distinct answer
profiles can be separated non-adaptively by two columns (one isolating a
profile from the other two, another separating that pair), $W_x>F_x$ can occur
only at $4$ versus $3$. In that case, the second question splits both sides of
its subtree into distinguishable pairs, yet no single third question splits
both sides. Every final choice is therefore dominated by one of two useful
final questions yielding hit vectors $(2,1)$ and $(1,2)$ across the two sides.
Selecting the final question by maximum likelihood given $z$ attains
$2+\sum_z\max_{i\in\{0,1\}} K(z\mid i)=3+\tau$ hits (whereas if clean feedback
cannot improve the branch, a fixed pair remains optimal).

Writing $a_q=\sum_x F_x$ and $s_q=\sum_x(W_x-F_x)\in\{0,1,2\}$, sequential
play starting with $q$ yields $a_q+\tau s_q$. Since $a_q\le B$, the optional
gain over one wait is
\[
 \max\bigl\{0,\ \max_q(a_q+\tau s_q-B)\bigr\}.
\]
Each intercept $a_q-B$ is a nonpositive integer, so the only candidate lines
positive anywhere on $[0,1]$ are $\tau$, $2\tau$, and $2\tau-1$, which obey
the fixed ordering $2\tau\ge\tau\ge 2\tau-1$ on $[0,1]$. Randomization cannot
improve a maximum over deterministic rules. Attaining $(2\tau-1)_+$ requires
two improving branches of at least four rows each (hence $n\ge 8$) and at
least four columns (since three columns can all be asked at once). The
witnesses below attain all four forms.
\end{proof}

\begin{figure*}[tbp]
\centering
\includegraphics[width=\textwidth]{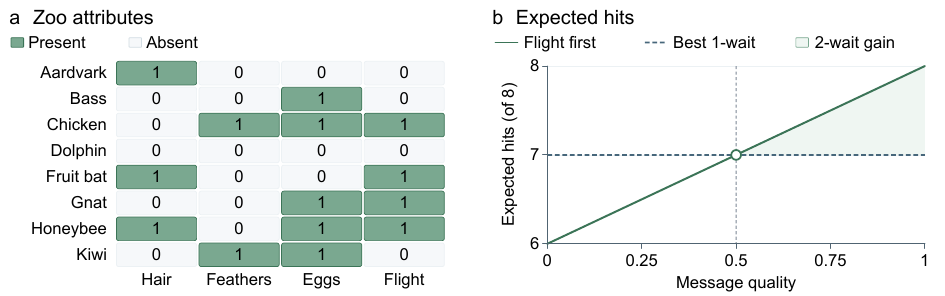}
\caption{An eight-row witness for Theorem~\ref{thm:four}. Values are the Zoo annotations.
On each branch after asking about flight, a clean second reply selects a question
that splits the remaining pair. An imperfect message raises expected hits above
the best one-wait score only to the right of the dotted line.}
\label{fig:threshold}
\end{figure*}

\paragraph{Witnesses and the Zoo threshold.}
Figure~\ref{fig:threshold} exhibits an eight-row, four-attribute witness from
UCI Zoo \citep{zoo} (\emph{hair}, \emph{feathers}, \emph{eggs}, \emph{flight}).
The best fixed triple identifies 6 of 8 animals, and either one-wait order
reaches $B=7$. Asking \emph{flight} first partitions the table into two groups
of four requiring different follow-ups (if \emph{flight}=0, ask \emph{eggs},
then \emph{feathers} for egg-layers and \emph{hair} otherwise; if
\emph{flight}=1, ask \emph{hair}, then \emph{eggs} for haired animals and
\emph{feathers} otherwise), yielding $(a_q,s_q)=(6,2)$ versus $(7,0)$,
$(6,0)$, and $(7,0)$ for the other three openings. Because the one-wait
planner can choose an alternative opening, the second wait yields $6+2\tau$
hits and beats $B=7$ only for $\tau>1/2$ (error rate below 25\% under a
symmetric bit-flip channel).

The remaining three forms are attained as follows: three columns spanning all
eight binary patterns give zero gain; the same four Zoo attributes on
unique-name row indices $1,2,3,12,20,27,41,63$ (one-based) give $B=6$ and
optimal sequential score $6+\tau$; and the five eight-row columns
\[
\begin{gathered}
00001111,\quad 11000000,\quad 00001100,\\
10001000,\quad 00100010
\end{gathered}
\]
give $B=6$ and $6+2\tau$ when opening with the first column. Among openings
tied at clean feedback ($\tau=1$), choosing the smaller slope $s_q$ dominates
at every $\tau\in[0,1]$ once fallback to $B$ is allowed, because positive
lines with distinct endpoints cannot cross on $(0,1)$.

\begin{table*}[tbp]
\centering\small
\setlength{\tabcolsep}{3pt}
\begin{tabular*}{\textwidth}{@{\extracolsep{\fill}}lrrrr@{}}
\toprule
\tgrp{Source} & \tgrp{Linear} & \tgrp{Threshold} & \tgrp{Any gain (\%)} & \tgrp{Threshold (\%)}\\
\midrule
\inputtable tables/appendix/last-count.tex
\bottomrule
\end{tabular*}
\caption{Exact enumeration for eight targets and four attributes. The middle columns count configurations giving gains $\tau$ and $(2\tau-1)_+$, respectively. The denominators include all row and column choices, including duplicated profiles.}
\label{tab:ap-last-count}
\end{table*}

\paragraph{Empirical prevalence and exact enumeration.}
We evaluate prevalence across three public attribute matrices: UCI Zoo (first
record per unique name, 100 rows, omitting nonbinary leg count and class
label), Flags \citep{flags} (all 194 records, 12 binary indicators at
zero-based indices 10--16 and 23--27), and Animals with Attributes~2
\citep{awa2} (50 classes, 85 binary attributes). Across all
$\binom{n}{8}\binom{m}{4}$ eight-target, four-attribute subtables
(Table~\ref{tab:ap-last-count}), a clean second wait improves accuracy in only
0.50\% of Zoo, 0.53\% of Flags, and 0.75\% of AwA2 tables. Expanding the menu
can first create useful branches and later supply non-adaptive substitutes:
across 4,096 uniform draws of eight AwA2 classes with nested random column
subsets, menus of 8, 16, and 85 attributes yield mean gains of 2.56, 3.45,
and 0.00~pp.

For exact four-column enumeration, identical profile multiplicity does not
change hits (each transcript identifies at most one row), and any gain
requires at least seven distinct profiles: an improving branch needs at least
four profiles, so with $\le 6$ distinct profiles the complementary branch has
at most two, allowing a single wait that batches the opening with the
improving branch's second question to attain the full score. Classifying all
$\binom{16}{7}+\binom{16}{8}=24{,}310$ supports of seven or eight four-bit
profiles with two independent solvers finds zero $2\tau$ configurations; exact
counts follow by weighting eight-profile supports by $\prod_i f_i$ and
seven-profile supports (one repeated profile) by
$(\sum_i f_i - 7)\prod_i f_i / 2$.

For the full 85-attribute AwA2 menu (where all 50 class profiles are
distinct), we prune all eight-class sets for which any pair of initial
questions splits the rows into four separable pairs (encoded via bit-sets over
\stat{last-full-pairs} distinct effective partitions matching $(2,2,2,2)$
counts across halves). Evaluating both one-wait orders against the sequential
optimum on the \stat{last-full-remaining} surviving sets (verified against
direct calculation on \stat{last-check-all} small cases) yields
\stat{last-full-use} gains among all \stat{last-full-total} eight-class sets:
\stat{last-full-linear} linear ($\tau$) and \stat{last-full-threshold}
threshold ($(2\tau-1)_+$). These percentages characterize finite attribute
menus rather than prevalence in natural dialogue.
\FloatBarrier
\section{Can a language model clear the threshold?}
\label{app:indirect}

We evaluate whether language models can clear the $\tau>1/2$ threshold of
Theorem~\ref{thm:four} using Circa \citep{circa}, where human respondents
wrote indirect replies to yes--no questions across ten situations. From 34,268
released rows, we retain 22,406 replies (22,290 distinct situation--question--reply
triples) with a definite majority yes/no label across 2,942 questions containing
both polarities (under the alternative relaxed coding, 27,457 rows and 27,316
distinct triples across 3,136 questions; repeated eligible triples share the
same polarity and retain their multiplicities). While replies are human-authored,
the underlying target profiles are simulated, so successive answers can come
from different respondents.

\paragraph{Controlled protocol and language inputs.}
Across all $\binom{16}{8}=12{,}870$ sets of eight distinct four-bit profiles
(including 1,344 threshold tables where both one-wait orders reach 7/8 = 87.50\%
under clean feedback), we assign four distinct questions uniformly without
replacement to the columns within each situation, sample a reply uniformly from
the empirical pool for the required question and polarity, and convert it to one
bit using the reader model (no identifiers or frequencies are provided). All
expectations average over question assignments, targets, and replies with equal
weight across the ten situations.

To obtain a binary decision, we prompt the reader for the implied simple answer
under three conditions: \emph{Full} (situation, question, and reply),
\emph{Reply} (reply only), and \emph{Omit} (situation and question with a
missing-response marker, so predictions cannot vary with the target at a fixed
question). We score next-token logits for \texttt{A} and \texttt{B} under both
polarity orderings and predict \emph{yes} iff the mean aligned logit difference
is strictly positive.

\begin{table}[tbp]
\centering\small
\setlength{\tabcolsep}{2pt}
\begin{tabular*}{\linewidth}{@{\extracolsep{\fill}}llrrrr@{}}
\toprule
\multirow{2}{*}{\tgrp{Model}} & \multirow{2}{*}{\tgrp{Input}} & \multicolumn{2}{c}{\tgrp{Plan only}} & \multicolumn{2}{c}{\tgrp{All replies}}\\
\cmidrule(lr){3-4}\cmidrule(l){5-6}
 &  & \thd{$\delta$} & \thd{Acc.} & \thd{One} & \thd{Two}\\
\midrule
\inputtable tables/appendix/indirect-compact.tex
\bottomrule
\end{tabular*}
\caption{Identification on threshold profiles (\%). Plan only
keeps the true answers for final identification. For all replies,
the model's interpretations are the only observations. One and Two
count waits. The perfect one-wait score is 87.50\%.}
\label{tab:indirect}
\end{table}

\paragraph{Noisy planning with verified final answers.}
Matching Theorem~\ref{thm:four}, we first allow errors only in the planning bit
about reply~2 while keeping true answers for final decoding, using the model's
literal output without inverting errors on the evaluation situation. Let
$\delta_q$ be the signed difference between the reader's \emph{yes} rate on
positive versus negative replies to question $q$ (positive, zero, and negative
on 2,823, 100, and 19 questions for full Qwen3-4B), and $\delta$ its uniform
mean across questions. For each profile set, we select a clean-optimal opening
with the fewest branches needing reply~2 (breaking ties by fixed pair when
optimal, then column order). On the threshold family, a clean-optimal tree
scores $(6+\delta_{r_0}+\delta_{r_1})/8$, averaging to $(6+2\delta)/8$ across
uniform column marginals (an independent planning bit drawn given the first
branch drops accuracy to 75\%). Providing situation and question (\emph{Full})
places both 4B and 2B readers above the 87.50\% threshold, whereas \emph{Reply}
alone leaves both below it (Table~\ref{tab:indirect}).

\paragraph{All-inferred replies and informed one-wait benchmark.}
Next, reader errors also enter final decoding. For each held-out situation, the
planner estimates two global conditional \emph{yes} rates by averaging uniformly
over qualifying questions in the other nine situations, computes leaf
profile likelihoods under those forecast rates, selects the maximum-likelihood
profile at each leaf, and optimizes batches via backward induction (asking each
question at most once). Scoring evaluates the selected policy under the
\emph{actual} question-specific response rates without post-hoc decoder
substitution. For three distinct columns with per-question observation
probabilities $f_i,g_i,h_i$, exact averaging over all $M(M-1)(M-2)$ distinct
question assignments uses inclusion--exclusion:
\begin{align*}
 &(\textstyle\sum f)(\textstyle\sum g)(\textstyle\sum h)
 -(\textstyle\sum fg)(\textstyle\sum h)\\
 &\quad-(\textstyle\sum fh)(\textstyle\sum g)
 -(\textstyle\sum gh)(\textstyle\sum f)
 +2\textstyle\sum fgh .
\end{align*}
Replacing the second planning bit with an independent copy drawn given the first
observed bit drops full 4B accuracy on threshold profiles to 62.19\%.

Under all-inferred replies, 4B achieves 79.95\% with two waits versus 71.12\%
with one wait (positive in all ten situations). We further compare against a
stronger \emph{informed} one-wait benchmark given each question's true
conditional error rates prior to planning (integrated exactly on the threshold
family via channel-equivalence classes and complement/permutation symmetry,
verified on small uncompressed games): 4B still leads by 2.29~pp on average
(79.95\% vs.\ 77.67\%; positive in 7/10 situations, range $-2.35$ to $5.97$~pp;
2.24~pp across all profiles), whereas 2B trails its informed benchmark (70.73\%
vs.\ 73.13\%, $-2.41$~pp, positive in 3/10 situations).

\begin{table*}[tbp]
\centering\small
\setlength{\tabcolsep}{3pt}
\begin{tabular*}{\textwidth}{@{\extracolsep{\fill}}llrrrrrr@{}}
\toprule
\tgrp{Model} & \tgrp{Reader} & \tgrp{Majority} & \tgrp{Unanimous} & \tgrp{Gap} & \tgrp{Wins} & \tgrp{Low} & \tgrp{High}\\
\midrule
\inputtable tables/appendix/reading-main.tex
\bottomrule
\end{tabular*}
\caption{Three inferred replies on threshold profiles. Gap subtracts the clean single-wait score of 87.50\% from the unanimous score. Wins counts situations exceeding it. Low and High omit one situation at a time, holding the fitted models fixed. These ranges are not confidence intervals.}
\label{tab:ap-reading-main}
\end{table*}

\paragraph{Cross-situation adaptation and calibration.}
To test whether training closes the remaining gap to the clean 87.50\%
single-wait benchmark, we perform 10-fold leave-one-situation-out adaptation.
In each fold, we exclude from training any trimmed reply string
appearing in multiple situations and any question missing either polarity,
weighting retained questions equally (split evenly across polarities and
uniformly within each polarity; no vote counts or dialogue rewards enter
training, and the planner retains the frozen reader's forecasts). We train
rank-8 query/value LoRA adapters \citep{lora} ($\alpha=16$, no dropout, seed
$202612170+\text{fold}$) on the last eight transformer blocks for one shuffled
epoch across both label orders (0.02 label smoothing, gradient clip 1,
effective batch size 32, AdamW with weight decay 0.01, peak LR $5\times 10^{-5}$,
5\% warmup, cosine decay; BF16 backbone, FP32 adapters; 5,493 total updates per
backbone). For calibration and stacking, we fit $\ell_2$-regularized logistic
regression ($\lambda=1/2$ on squared slope norm, unpenalized intercept) on the
standardized aligned margins from \emph{Full} (2 features) or all three prompt
conditions (6 features). Even when restricted to the unanimous five-vote subset
(10,565 replies across 2,045 questions; 20 four-vote rows excluded), adapted 4B
reaches \stat{read-qwen-adapt}\% and stacked frozen scores reach
\stat{read-qwen-stack}\% (exceeding 87.50\% in only \stat{read-qwen-stack-wins}
of 10 situations; leave-one-situation-out mean range 87.18--88.38\%;
Table~\ref{tab:ap-reading-main}).

\section{Resources and reproducibility}
\label{app:resources}

\paragraph{Evidence and scope.}
The released supplement separates lightweight numerical reanalysis from full model execution, providing fitted predictions, anonymized grouping indices, checksums, test definitions, and scripts to regenerate all tables and figures. Stopping games (\textsc{GuessWhat?!}) and service-dialogue replays (MultiWOZ~2.1, CrossWOZ, RiSAWOZ) use recorded human utterances and annotations, whereas closed-loop execution pairs real CrossWOZ test goals with a scripted (or LLM-simulated) user rather than new human interactions. Attribute-menu search and Circa analyses are controlled diagnostics whose only human-authored text is the Circa replies.

\paragraph{Prespecified vs.\ exploratory analyses.}
Several primary contrasts were fixed before examining their test outcomes: the \textsc{GuessWhat?!} flag comparison at $c=0.05$ and confidence-based policies, the character-SVC domain-intent tests, the RiSAWOZ new-request slot contrast (formulated on MultiWOZ and CrossWOZ before acquiring RiSAWOZ), the turns 4--5 allocation contrast (specified after turns 2--3), and the closed-loop task-finish endpoint (specified prior to simulation). Follow-up analyses (including matched-length stopping and exact wait pruning, matched proposal counts and learned gates in simulation, indirect-reply vote subsets and adaptation, and post-hoc re-scoring diagnostics: retained gain shares, independent pairing, partial credit, cross-reader menus, and request-subgroup breakdowns) were developed iteratively on the same benchmark splits and saved trajectories rather than on new evaluation populations. These timelines reflect internal design records rather than external preregistration; because analyses share data and outcomes across stages, reported intervals are pointwise paired percentile intervals conditional on fixed predictions unless noted otherwise.

\paragraph{Reproducing the comparisons.}
The repository \texttt{README} maps each main and appendix table to its underlying numerical inputs and scripts. Our reanalysis module reproduces all reported ratios, post-hoc diagnostics, and validation-fitted gates directly from archived predictions and trajectories, holding validation choices fixed across 20,000 bootstrap resamples and reusing matched resampling streams for post-hoc contrasts. Figure~\ref{fig:example} depicts the twentieth eligible CrossWOZ test dialogue in the turns 4--5 window, and an accompanying verification script checks its translated English slot labels against the original Chinese release.

\paragraph{Computation.}
Local training and evaluation ran on an NVIDIA RTX PRO 6000 (96\,GB) using PyTorch~2.9.1, CUDA~12.8, and Transformers~4.57.1. Core baseline jobs required 2.79 GPU-hours (peak 11.3\,GB memory) and 0.94 CPU-hours, and the broader exploratory suite totaled 46.04 GPU-hours; subsequent LoRA fine-tuning and 8-seed closed-loop evaluations in Appendix~\ref{app:v2} required approximately 32 additional GPU-hours (including 21.7~GPU-hours for the 12 eight-seed closed-loop Qwen3-4B evaluations). Frontier 2-shot evaluations issued 16,252 cached API requests across DeepSeek-V4-Pro and GPT-6.3-Astra.

\paragraph{Sources and reuse.}
All experiments use public research benchmarks in accordance with their research terms: MultiWOZ~2.1 (MIT), CrossWOZ (Apache~2.0), RiSAWOZ (CC~BY-NC~4.0 data; MIT code), \textsc{GuessWhat?!} (Apache~2.0 code; object metadata only, no pixels), Circa (CC~BY~4.0 / CC~BY-SA~4.0), UCI Zoo and Flags (CC~BY~4.0), and AwA2 class attributes (no images). Source links, versions, and attributions appear in the accompanying documentation. We release only code and numerical packets; original text, images, and weights come from upstream providers.

\paragraph{Data privacy and release scope.}
No new human subjects data were collected, and released numerical packets omit user identifiers, contact details, image IDs, and verbatim utterances, retaining only numeric grouping indices needed for statistical audits. Deployment-time safety and outcome-disparity considerations appear in Ethical Considerations.

\end{document}